\documentclass[sigconf,nonacm]{acmart}
\usepackage{fvextra}
\usepackage{siunitx}
\usepackage{placeins} 

\renewcommand\footnotetextcopyrightpermission[1]{}
\usepackage{xcolor}

\AtBeginDocument{%
  }

\setcopyright{none}
\acmYear{2026}
\copyrightyear{2026}

\begin{document}

\title{LLMs as Automated Trading Strategy Generators}

\author{Niv Vaknin}
\affiliation{%
  \institution{Reichman University}
  \department{Efi Arazi School of Computer Science}
  \city{Herzliya}
  \country{Israel}}
\email{vaknin34@gmail.com}

\author{Daniel Yellin}
\affiliation{%
  \institution{Reichman University}
  \department{Efi Arazi School of Computer Science}
  \city{Herzliya}
  \country{Israel}}
\email{dannyyellin@gmail.com}

\renewcommand{\shortauthors}{Vaknin and Yellin}

\begin{abstract}
Many domains require transforming large datasets into solutions that are both \emph{executable} and \emph{explainable}, despite large design spaces and limited model context. Pure LLM prompting is often brittle, opaque, and non-deterministic, particularly when numerical analysis and repeated evaluation are required. We propose a layered agentic framework for synthesizing inspectable executable artifacts. The framework (i) grounds reasoning using external web context and
summary statistics extracted from the available historical data by
LLM-generated analysis code, (ii) delegates numerical computation to
deterministic code-execution tools, (iii) produces paired solution
representations, a human-readable natural-language specification and
corresponding machine-executable code to support rule-to-code inspection,
and (iv) explores the solution space through an iterative
reflect--debug--retest loop.

We instantiate this framework in ATSG (Algorithmic Trading Strategy Generator). Given an asset 
ticker, ATSG produces a structured natural-language strategy, corresponding deterministic Python 
code, and a reproducible backtest report. The LLM is used during strategy design and code 
generation, but not during trading-time execution.
This bounded form of auditability is obtained by exposing the rules,
implementation, and execution results for inspection and inconsistency detection.
It does not imply that LLM-generated reasoning is inherently correct.

We evaluate ATSG on 19 assets spanning equities, commodities, and
cryptocurrency. For each asset, ATSG generates five candidates and reports
metric-specific best-of-five comparisons, thereby evaluating the coverage
of the complete generated candidate set rather than the expected quality of
a single generation. In full-window backtests, the ATSG candidate set
attains the strongest trade-level Sharpe statistic for 14/19 assets and the
least severe normalized drawdown for 14/19 assets relative to Momentum and
simple-moving-average baselines. Under a strict chronological out-of-sample
split, at least one frozen ATSG candidate attains the strongest trade-level
Sharpe statistic for 12/19 assets without test-period revision. Independent
LLM judges assign an average clarity-and-consistency score of 3.53/5, while 3.4 of five
candidates pass the final evaluation on average, with a recorded mean loop
count of 1.50. These results demonstrate the feasibility of using
off-the-shelf LLMs to synthesize traceable and reproducible strategy
artifacts under simplified backtesting assumptions, rather than establishing
production-ready trading profitability.
\end{abstract}

\maketitle

\hypersetup{
  pdfauthor={Niv Vaknin and Daniel Yellin},
  pdftitle={LLMs as Automated Trading Strategy Generators}
}

\section{Introduction}

Many domains require transforming large datasets into candidate solutions that are both \emph{executable} and \emph{explainable}. Examples include deriving diagnostic rules from clinical data, synthesizing control policies, or generating trading strategies from historical market observations. These tasks are difficult not only because the underlying datasets may exceed an LLM's context window, but also because the space of possible rules, parameters, and constraints is often combinatorial. Although large language models (LLMs) can generate natural-language rationales and executable code, direct prompting is frequently brittle, difficult to reproduce, and poorly suited to numerical analysis or repeated empirical evaluation.

A practical system for such tasks must address four requirements: it must reason over datasets that cannot be supplied directly in full, search a large solution space, expose its intermediate and final outputs for inspection, and produce behavior that is deterministic once a solution has been selected. Recent work has improved LLM reasoning for financial applications. For example, Trading-R1~\cite{Xiao2025TradingR1} uses multi-stage reinforcement learning to align model outputs with trading principles. However, many existing approaches require domain-specific training or invoke an LLM repeatedly at decision time. Their behavior may therefore vary across executions, and the connection between the model's reasoning and the actions ultimately taken can be difficult to inspect or reproduce.

We investigate an alternative, artifact-first approach in which the LLM is used during solution design rather than during final execution. The proposed framework first gathers lightweight external context and asks the model to specify which dataset summaries are required. Deterministic code is then generated and executed over the full dataset to compute those summaries. Using the resulting context, the system synthesizes a structured natural-language solution, translates it into executable code, and evaluates the implementation through an iterative reflect--debug--retest loop. The workflow records the generated rules, code, execution traces, and evaluation results in shared state, making inconsistencies easier to detect and enabling the final artifact to be inspected, modified, and executed without further LLM calls.

We instantiate this framework in algorithmic trading through ATSG (Algorithmic Trading Strategy Generator). Trading provides a demanding case study because a strategy must map market information available up to time \(t\) into an action at time \(t\),
\(\{\text{long}, \text{short}, \text{flat}\}\), without access to future observations, while remaining backtestable and reproducible. ATSG produces a natural-language strategy specification, corresponding deterministic Python code, and a backtest report rather than relying on an LLM to make trading decisions at runtime.

The scope of our claims is deliberately limited. We do not claim that ATSG produces deployment-ready profitable strategies, that it outperforms all quantitative or machine-learning approaches, or that LLM-generated reasoning is inherently correct. Instead, we study whether off-the-shelf LLMs can be embedded in a controlled agentic workflow that converts their proposed reasoning into traceable, executable, and reproducible artifacts. In this paper, \emph{auditability} refers to making the rules, implementation, and observed execution behavior available for inspection and inconsistency detection. Backtesting provides an execution-based validation signal that can expose implementation errors and empirically weak rule sets, but it does not by itself guarantee semantic correctness, out-of-sample generalization, or deployable financial performance.

\subsection{General Challenges and Design Requirements}

We identify four requirements that motivate the design of our agentic workflow:

\begin{itemize}
    \item \textbf{(R1) Scale:} Operate over datasets that exceed the LLM context window by using compact, reproducible summaries computed from the full data, while keeping downstream reasoning grounded in those summaries.

    \item \textbf{(R2) Search and refinement:} Explore a large combinatorial space of candidate rules, parameters, and constraints through iterative generation, evaluation, and revision rather than relying on a single prompt or exhaustive brute-force search.

    \item \textbf{(R3) Traceability and inspectability:}
    Emit explicit intermediate and final artifacts,
    including dataset summaries, natural-language rules, executable code, and
    evaluation reports, so that the path from the human-readable natural-language
    strategy specification through its executable implementation to observed
    execution can be inspected, debugged, and modified.

    \item \textbf{(R4) Deterministic execution:} Produce a final executable artifact whose behavior is repeatable for fixed inputs and code, without requiring additional LLM calls at decision time.
\end{itemize}

These requirements are complementary. Scaling requires separating numerical
computation from language-model reasoning. Search requires an evaluation signal
that can guide revision. Traceability requires preserving and aligning the
artifacts produced at each stage so that their correspondence can be inspected.
Deterministic execution requires shifting the LLM from runtime decision-making
to design-time synthesis.

\subsection{ATSG Overview}

We present \textbf{ATSG} (Algorithmic Trading Strategy Generator), a layered multi-agent pipeline that instantiates the proposed artifact-first workflow for algorithmic trading. Given an asset ticker, ATSG (i) gathers lightweight asset context, (ii) determines which time-series summaries are needed, (iii) generates and executes deterministic analysis code over the historical dataset, (iv) synthesizes a structured natural-language strategy, (v) translates the strategy into deterministic Python, and (vi) evaluates the resulting artifact through backtesting and an iterative reflect--debug--retest loop.

The output of each run is not a sequence of LLM trading decisions, but a persistent set of inspectable artifacts: asset context, an analysis plan, computed dataset summaries, a natural-language strategy specification, executable code, and an evaluation report. Once generated, the final strategy can be executed repeatedly on fixed inputs without further LLM involvement.

We evaluate ATSG on 19 assets spanning equities, commodities, and
cryptocurrency. For each asset, the system generates five candidate
strategies. For each reported metric, we compare the strongest value among
the executable ATSG candidates with the corresponding values of the
Momentum and simple-moving-average baselines. The evaluation therefore
characterizes metric-specific best-of-five coverage rather than the
performance of one universally selected strategy. Under a strict
chronological split, training from 2015-01-01 to 2024-01-01 and testing from
2024-01-01 to 2025-06-01, the frozen ATSG candidate sets achieve competitive
performance relative to the baselines while preserving deterministic
execution and explicit rule-to-code traceability.

\subsection{Contributions}

This paper makes five contributions:

\begin{itemize}

    \item \textbf{An artifact-first agentic synthesis framework:}
    We introduce a layered workflow that transforms a problem specification and large dataset into a structured natural-language solution, corresponding executable code, and an evaluation report. The LLM is used during design and refinement, while the final artifact executes without further LLM calls.

    \item \textbf{Code-executed dataset analysis and summarization:}
    Rather than supplying the full dataset to the LLM or relying on unsupported numerical reasoning, the framework allows an agent to specify which summaries are required and delegates their computation to executable code operating over the complete dataset.

    \item \textbf{Traceable and inspectable solution artifacts:}
    ATSG preserves the intermediate and final outputs of the workflow, including
    the analysis plan, dataset summaries, strategy rules, generated code,
    execution traces, and evaluation results. Explicit rule-to-code traceability
    supports inspection, debugging, modification, and inconsistency detection.

    \item \textbf{Execution-guided refinement with distinct failure paths:}
    We develop a reflect--debug--retest loop that treats implementation failures and solution-quality failures separately. Runtime errors are returned to the code-generation stage, whereas empirically weak strategies are returned to the strategy-generation stage with evaluation feedback.

    \item \textbf{An empirical study of executable strategy synthesis:}
    We evaluate the complete five-candidate generation-and-comparison workflow
    across 19 assets spanning equities, commodities, and cryptocurrency. The
    study examines financial performance under full-window and strict
    chronological out-of-sample settings, candidate-level final-evaluation
    success, recorded refinement effort, rule clarity and internal consistency,
    and qualitative evidence of asset-specific strategy tailoring.
        
\end{itemize}

\section{Related Work}

We situate ATSG at the intersection of automated trading-rule discovery, tool-using language-model systems, and recent LLM-based trading agents. Prior work differs along three dimensions that are central to our setting: when the LLM is invoked, what artifact the system produces, and whether the resulting behavior can be reproduced without additional model calls. Many existing trading agents invoke an LLM repeatedly at decision time and emit individual actions or portfolio updates. ATSG instead uses the LLM during strategy synthesis and refinement, then emits a persistent strategy artifact consisting of plain-language rules, corresponding executable code, and evaluation results.

The distinguishing objective of ATSG is therefore not merely to generate
trading decisions, but to produce an inspectable and repeatable implementation
whose rule logic can be traced to deterministic execution. Such inspectability
is particularly important in safety-critical and highly regulated domains,
where generated artifacts require careful review before use. Rule-to-code
traceability supports debugging, modification, and inconsistency detection.

\paragraph{Context-window limitations and retrieval/summary mechanisms}
A central challenge for LLM-based systems operating over time-series data is
that the full historical record typically exceeds the model's context window,
making direct inclusion of the raw dataset impractical. Retrieval-Augmented
Generation (RAG) conditions generation on externally retrieved
information~\cite{lewis2021rag}. In our setting, however, the primary difficulty
is not retrieving a small number of relevant snippets. It is producing compact,
asset-specific characterizations of the full available history. Approaches such
as MemGPT~\cite{packer2024memgpt} and Recursive Language
Models~\cite{zhang2026rlm} extend effective context through persistent memory or
iterative retrieval. Practical agent systems also use persistent memory to
supply project-specific context across interactions. Claude Code supports this
through hierarchical instruction files and auto memory~
\cite{Anthropic2026ClaudeCodeMemory}. Generative Agents stores
observations in a memory stream and retrieves them using a score that combines
recency, importance, and relevance~\cite{Park2023GenerativeAgents}.

ATSG takes a complementary approach. Conditioned on the retrieved asset context and the downstream strategy-synthesis objective, an Analysis Tutor agent proposes which time-series analyses should be computed and provides a justification for each selection. 
The Data Analysis / Execution Agent then generates and executes the
corresponding analysis code over the complete dataset, producing a compact
summary artifact for downstream strategy synthesis. This separates stochastic analysis specification and code generation from deterministic numerical execution, reduces reliance on unsupported model arithmetic, and makes the computed summaries reproducible for fixed code and data.

\paragraph{Rule discovery via evolutionary search}
Early work on automated strategy discovery uses evolutionary and genetic algorithms to search large, predefined spaces of technical trading rules. Allen and Karjalainen~\cite{ALLEN1999}, for example, represent trading rules as compositional expressions over technical indicators and optimize them through genetic search, evaluating performance under transaction costs and multiple data splits. 

Such approaches demonstrate systematic exploration of parameterized rule spaces and can yield explicit, executable rule expressions.

Evolutionary rule discovery is complementary to ATSG's approach. Rather than
optimizing only within a fixed rule grammar, ATSG uses an LLM to propose
semantically described strategy logic conditioned on asset context and computed
dataset summaries. It also preserves a staged artifact trace---from analysis
plan and summary statistics to natural-language rules, executable
implementation, and evaluation results. The distinction is therefore not that
evolutionary strategies are necessarily uninterpretable, but that ATSG
emphasizes rationale-bearing rule specifications and explicit traceability
across the complete synthesis workflow.

\paragraph{LLM-based trading agents and reflective decision-making}
Recent work explores LLMs as online decision-making agents that repeatedly interpret textual and numerical inputs and produce trading actions. CryptoTrade~\cite{Li2024Reflective} combines on-chain and off-chain signals in a reflective agent that revises daily trading decisions, drawing on verbal-feedback mechanisms related to Reflexion~\cite{shinn2023reflexionlanguageagentsverbal}. Lopez-Lira~\cite{LopezLira2025} studies heterogeneous LLM agents, including value investors and market makers, interacting in a simulated order-book environment. This work highlights both the potential of LLM-mediated market behavior and the difficulty of obtaining stable, reproducible profit-seeking policies. Trading-R1~\cite{Xiao2025TradingR1} instead uses a multi-stage reinforcement-learning curriculum to improve structured financial reasoning and investment-thesis generation, but requires domain-specific model training and continues to rely on model inference during decision-making.

\paragraph{LLM-assisted alpha mining and portfolio construction}
A related line of work uses LLMs to propose candidate alpha signals, formulas, or investment hypotheses that are subsequently evaluated and combined by downstream components. Kou et al.~\cite{Kou2024Automate}, for example, generate candidate alphas with LLMs, evaluate them through specialized agents, and aggregate them into a multi-asset portfolio using learned weighting. The primary objective in this setting is scalable alpha discovery and portfolio construction rather than the synthesis of a complete, persistent trading strategy with explicit entry, exit, and risk-management rules.

\paragraph{End-to-end LLM-enhanced trading systems}
Other systems integrate LLM-derived information into broader quantitative trading pipelines. These approaches commonly use textual sources such as financial news, reports, or social-media content to derive sentiment or auxiliary features that are combined with conventional technical indicators. Zhou et al.~\cite{Zhou2025End-To-End}, for example, integrate LLM-based sentiment signals with traditional market indicators to drive trading decisions. In such systems, the LLM typically serves as an information-processing or signal-generation component within a larger execution architecture.

\paragraph{Traceability across software artifacts}
Recent work has introduced explicit traceability mechanisms for LLM-assisted
software development. TraceDev constructs a heterogeneous directed graph that
links requirements, design models, and code artifacts, and uses missing links
to guide iterative refinement~\cite{Chen2026TraceDev}. ATSG provides a narrower,
domain-specific form of traceability by preserving the artifacts needed to
inspect the correspondence between human-readable natural-language trading
rules and their executable implementation. This allows a trader to assess the
stated rule logic in domain terms and a programmer to inspect how those rules
are represented in code. ATSG does not construct a TraceDev-style traceability
graph or automatically validate completeness across artifacts.

\paragraph{Gap relative to ATSG}
Across these research directions, systems differ in both their objectives and execution models. Online trading agents invoke LLMs repeatedly to produce actions; alpha-mining systems generate and combine predictive signals; and LLM-enhanced pipelines use model outputs as features within broader trading architectures. These approaches do not generally prioritize the synthesis of a persistent strategy artifact that exposes the complete path from proposed rule logic to executable implementation and observed behavior.

ATSG addresses this complementary objective by using LLMs during strategy design and refinement rather than during trading-time execution. It combines LLM-guided analysis selection, deterministic computation over the historical dataset, and iterative reflection~\cite{shinn2023reflexionlanguageagentsverbal} to produce a structured natural-language strategy, corresponding executable code, and an evaluation report as first-class outputs. For fixed code and inputs, the resulting strategy executes repeatably without additional LLM calls. 
Its explicit rule-to-code correspondence supports inspection, debugging, modification, and inconsistency detection.

\section{ATSG Method}
\label{sec:method}

\begin{figure*}[t]
  \centering
  \includegraphics[width=\textwidth]{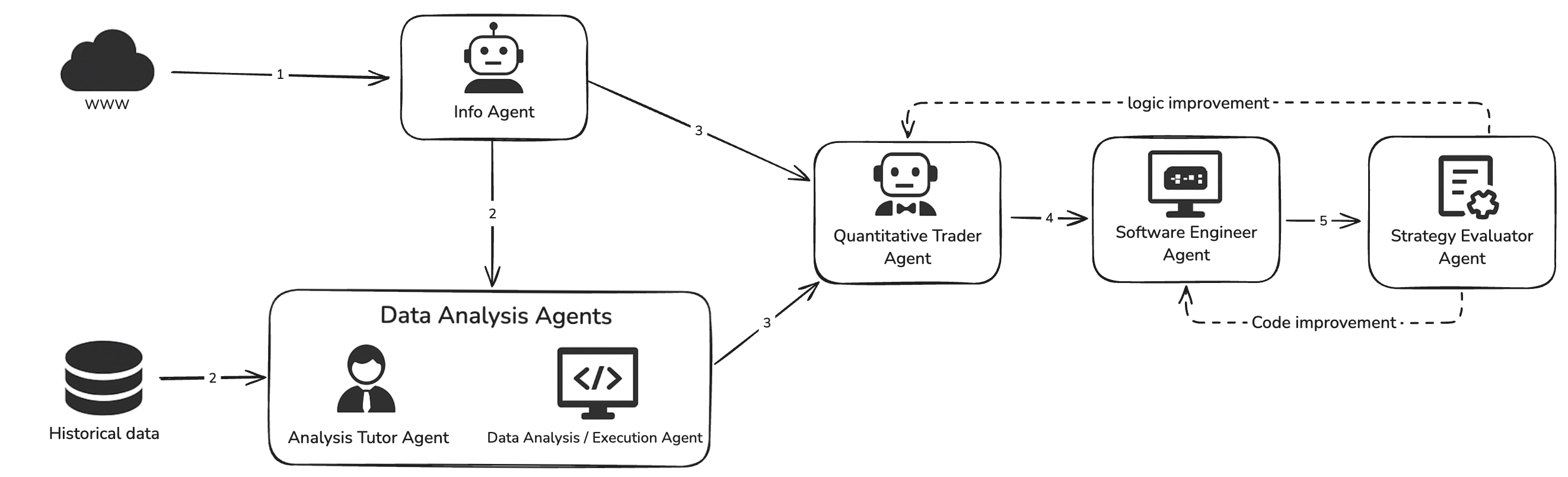}
  \caption{ATSG workflow. External asset context and deterministically computed dataset summaries ground strategy synthesis. The resulting natural-language rules are translated into Python and evaluated through causal backtesting. Execution failures trigger code debugging, whereas empirically weak strategies trigger rule refinement in the reflect--debug--retest loop.}
  \Description{A workflow diagram showing asset-context retrieval and deterministic dataset-summary computation feeding a strategy-generation stage. The generated rules are translated into Python and evaluated through backtesting. Execution errors are routed to the code-generation stage, while weak evaluation results are routed to the strategy-generation stage for revision.}
  \label{fig:pipeline}
\end{figure*}

ATSG is a layered multi-agent pipeline that maps an asset ticker and its historical OHLCV data to a persistent set of inspectable strategy artifacts. These outputs comprise (i) a structured natural-language rule specification, (ii) executable Python code implementing those rules, and (iii) an evaluation report containing metrics such as normalized P\&L, a
trade-level Sharpe statistic, normalized drawdown, and trade-level accuracy. The workflow also preserves intermediate artifacts---including retrieved context, analysis plans, computed summaries, rule revisions, code versions, and execution diagnostics---in shared state for traceability.

The stages that invoke an LLM---including analysis selection, strategy-rule generation, and code generation---are not guaranteed to produce identical outputs across repeated runs. Separate ATSG runs may therefore generate different analysis plans, strategies, or implementations for the same asset. Once a particular Python implementation has been generated, however, its behavior is repeatable: executing the same code on the same data under the same backtesting assumptions produces the same trading actions and evaluation results. ATSG therefore uses the LLM to synthesize candidate strategy artifacts, but does not require an LLM to make individual trading decisions during execution.

Each candidate is evaluated in a \emph{causal backtest simulation}. At time \(t\), the strategy selects one action from
\(\{\text{long}, \text{short}, \text{flat}\}\), using a fixed position size of one unit and only information available up to \(t\). 
The resulting execution traces and performance metrics provide feedback for debugging implementation failures, identifying inconsistent behavior, and refining empirically weak rule sets.

\subsection{Pipeline and Artifacts}
\label{subsec:pipeline}

ATSG is implemented as a stateful workflow using LangGraph~\cite{LangGraph}. Agents do not communicate through unconstrained conversation alone; instead, each stage reads from and writes to a shared state containing the asset identifier, retrieved context, analysis plans, generated code, computed summaries, candidate strategy specifications, execution traces, and evaluation results. This shared state provides an explicit record of the inputs and outputs passed between stages and supports the reflect--debug--retest loop described in Section~\ref{subsec:loop}. Figure~\ref{fig:pipeline} provides a high-level view of the workflow.

Each ATSG run produces the following inspectable artifacts:

\begin{itemize}

  \item \textbf{Asset context:}
  A concise description of the target asset, including information such as sector, market characteristics, and qualitative risk drivers retrieved from publicly available sources. This context conditions subsequent analysis selection but is not treated as a complete or authoritative representation of the asset.

  \item \textbf{Analysis plan:}
  A structured list of time-series analyses to compute, together with a justification for each choice. The Analysis Tutor selects these analyses based on the retrieved asset context and the downstream objective of constructing a trading strategy.

  \item \textbf{Analysis code:}
  Python code generated to implement the requested analyses over the historical OHLCV dataset. Because this code is produced by an LLM, different ATSG runs may generate different implementations or select different analyses.

  \item \textbf{Dataset summaries:}
  Compact statistical reports produced by executing the generated analysis code over the complete historical dataset. Examples include volatility estimates, return-distribution characteristics, tail-risk proxies, and autocorrelation statistics. For fixed analysis code and input data, these summaries are reproducible. Their numerical values are computed by program execution rather than by the LLM itself.

  \item \textbf{Strategy specification:}
  A structured natural-language description of the candidate strategy, including entry and exit conditions, filters, position logic, and risk-management rules, together with a rationale linking the proposed rules to the available context and summaries.

  \item \textbf{Executable implementation:}
  Python code generated from the strategy specification. This artifact implements the trading rules and can be executed without further LLM calls. Its behavior is repeatable for fixed code, data, and backtesting assumptions.

  \item \textbf{Evaluation report:}
  Backtest metrics, execution traces, runtime errors, and diagnostic feedback. These outputs are used either to debug implementation failures or to guide revision of empirically weak strategy rules.

\end{itemize}

The workflow preserves successive versions of each candidate's strategy
specification, executable code, and evaluation report rather than retaining
only the candidate's final version. This record enables inspection of how evaluation feedback changes the generated rules and implementation across iterations. Appendix~\ref{app:example-artifacts} provides representative excerpts of the artifacts produced for one asset.

Unless stated otherwise, all LLM-based stages use \texttt{GPT-o3-mini}. This model choice governs analysis selection, natural-language strategy synthesis, and code generation, but not the numerical execution of the generated programs. Repeatability therefore applies to the execution of a selected artifact, not to the complete ATSG synthesis process.

\subsection{Agents and Responsibilities}
\label{subsec:agents}

ATSG decomposes the synthesis workflow into specialized roles with bounded responsibilities and explicit interfaces through the shared state. Table~\ref{tab:agents} summarizes the primary inputs, invocation pattern, and output artifacts of each role.

\begin{table*}[t]
\caption{ATSG agents, their principal inputs, invocation pattern, and output artifacts.}
\centering
\small
\begin{tabular}{@{}p{2.8cm}p{4.0cm}p{5.0cm}p{4.1cm}@{}}
\toprule
\textbf{Agent / Role} &
\textbf{Primary Inputs} &
\textbf{Invocation in the Workflow} &
\textbf{Output Artifact(s)} \\
\midrule

Info Agent &
Asset ticker and problem specification &
Invoked once at the beginning of each ATSG run to gather lightweight contextual information about the target asset &
Asset-context narrative describing sector, market characteristics, qualitative risk drivers, and relevant regimes \\

\addlinespace[3pt]

Analysis Tutor &
Asset context and downstream strategy-synthesis objective &
Invoked after context retrieval to determine which time-series analyses should
be computed and why they are relevant for the target asset &
Analysis plan defining the required statistics and a justification for each
selection \\
\addlinespace[3pt]

Data Analysis / Execution Agent &
Analysis plan, historical-data schema, and historical OHLCV data &
Invoked after the Analysis Tutor produces the analysis plan. The agent generates the requested analysis code, executes it over the historical dataset, and, if execution fails, uses the resulting runtime diagnostics to repair and retry the code internally &
Executable analysis code, computed dataset summaries, and execution diagnostics retained in the shared state \\

\addlinespace[3pt]

Quant Trader
(Solution Agent) &
Asset context, computed dataset statistics, and, during reflection, evaluation feedback &
Invoked once for initial candidate generation and again whenever strategy-quality feedback triggers revision of the trading logic &
Structured natural-language strategy specification containing entry, exit, filtering, position, and risk-management rules, together with supporting rationale \\

\addlinespace[3pt]

Software Engineer &
Strategy specification and, during debugging, strategy-code execution errors &
Invoked after each strategy specification and again whenever the generated
strategy implementation fails to execute successfully &
Executable Python implementation of the candidate trading strategy \\

\addlinespace[3pt]

Strategy Evaluation
(Tester) &
Strategy implementation, historical OHLCV data used for evaluation, backtesting
configuration, and evaluation metrics &
Invoked after each strategy-code version. Execution failures are routed to the
Software Engineer, whereas empirically weak strategies are routed to the Quant
Trader for rule refinement &
Evaluation report containing performance metrics, execution traces, runtime
errors, and diagnostic feedback \\

\bottomrule
\end{tabular}
\label{tab:agents}
\end{table*}

\paragraph{Info Agent.}
The Info Agent is invoked once at the beginning of each ATSG run. Given the asset ticker and the trading-strategy generation objective, it retrieves lightweight contextual information from publicly available sources, including the asset's business or sector classification, market characteristics, qualitative risk drivers, and notable historical regimes. It aggregates this information into a concise asset-context narrative that is stored in the shared state and used by the Analysis Tutor and Quant Trader to condition subsequent analysis selection and strategy synthesis. The retrieved context is intended to provide domain grounding rather than a complete or authoritative representation of the asset.

\paragraph{Analysis Tutor (Summary-Proposer) Agent.}
The Analysis Tutor is invoked after the Info Agent has produced the asset-context narrative. Conditioned on this context and the downstream objective of synthesizing a trading strategy, it determines which time-series analyses should be computed over the historical OHLCV data. Candidate analyses may include volatility estimation, return-distribution characteristics, autocorrelation across selected lags, trend behavior, and outlier or tail-risk prevalence.

For each requested analysis, the agent provides a justification explaining how the resulting information may support subsequent strategy design. Its output is a structured \emph{analysis plan} stored in the shared state; it does not inspect the complete raw dataset directly or compute the requested numerical values. The plan is subsequently consumed by the Data Analysis / Execution Agent, which generates and executes the required analysis code.

\paragraph{Data Analysis / Execution Agent.}
The Data Analysis / Execution Agent receives the analysis plan produced by the Analysis Tutor together with the historical-data schema and OHLCV dataset. It uses an LLM to generate Python code implementing the requested analyses, then executes that code over the complete historical record to produce the corresponding summary statistics.

Because the analysis code is generated by an LLM, different ATSG runs may produce different implementations. Once a particular implementation has been generated, however, executing that code on the same dataset produces repeatable numerical results. If execution fails because of syntax, runtime, or data-alignment errors, the agent uses the resulting diagnostics to repair the code and retry within an internal loop.

The stage returns the executable analysis code, a summary artifact containing
the computed statistics, and any execution diagnostics to the shared state.
These statistics provide the Quant Trader with compact, data-grounded inputs
while avoiding unsupported numerical reasoning by the LLM and the need to place
the complete historical dataset in the model context.

\paragraph{Quant Trader (Solution) Agent.}
The Quant Trader receives the retrieved asset context and computed dataset
statistics from the shared state and uses them to synthesize a candidate trading strategy in structured natural language. The specification defines the strategy's entry and exit conditions, filters, position logic, and risk-management rules, together with a rationale linking those choices to the available contextual and statistical evidence.

The agent is invoked once to produce the initial candidate and may be invoked again during the reflection loop when the evaluation stage identifies empirically weak behavior. In that case, it receives diagnostic feedback such as poor profitability, excessive drawdown, or sensitivity to particular market conditions and revises the rule set accordingly.

Its output is intended to be explicit enough for direct implementation by
the Software Engineer and for later inspection by a human reviewer. This
inspectability supports debugging and inconsistency detection.

\paragraph{Software Engineer Agent.}
The Software Engineer receives the structured natural-language strategy
specification produced by the Quant Trader and translates it into executable
Python code. The generated implementation encodes the specified entry, exit,
filtering, position, and risk-management rules for use within the backtesting
environment. 

The prompt further instructs the agent to enumerate the trading
rules in an implementation plan, implement all aspects of the Quant Trader's
instructions, and avoid modifying the strategy or introducing new trading
ideas. These constraints are intended to preserve correspondence between the
natural-language specification and the generated code.

The agent is invoked after each new or revised strategy specification. If the implementation fails because of syntax, runtime, or data-alignment errors, the Strategy Evaluation Agent returns the relevant error trace and execution context. The Software Engineer then repairs the implementation while preserving the intended strategy logic and resubmits it for evaluation.

Because the implementation is generated by an LLM, separate invocations may produce different code. Once a particular implementation has been generated, however, its execution is repeatable for fixed data and backtesting assumptions. The generated code and successive repaired versions are retained in the shared state to support inspection of the correspondence between the natural-language rules and their executable implementation.

\paragraph{Strategy Evaluation (Tester) Agent.}
The Strategy Evaluation Agent receives the generated strategy implementation, historical OHLCV data, the backtesting configuration, and the selected evaluation metrics. It executes the candidate strategy in a causal backtest and records performance measures such as normalized P\&L, a trade-level Sharpe statistic, normalized drawdown, and trade-level accuracy, together with execution traces and diagnostic information.

The agent distinguishes between two failure types. If the code does not execute successfully because of syntax, runtime, or data-alignment errors, it returns the relevant error trace and execution context to the Software Engineer for implementation repair. If the code executes successfully but the resulting strategy fails to satisfy the empirical acceptance criterion, it returns performance diagnostics to the Quant Trader for revision of the strategy rules.

For a fixed strategy implementation, evaluation dataset, and backtesting
configuration, the evaluation results are repeatable.
The evaluation report provides an execution-based feedback signal for identifying implementation failures and empirically weak rule sets.

\subsection{Reflect--Debug--Retest Loop}
\label{subsec:loop}

Like Reflexion~\cite{shinn2023reflexionlanguageagentsverbal},
Self-Refine~\cite{Madaan2023SelfRefine}, and
AgentCoder~\cite{Huang2023AgentCoder}, ATSG uses iterative feedback to refine
generated artifacts through its reflect--debug--retest loop. In ATSG, this
general refinement pattern is specialized by routing feedback according to
failure type. After each strategy implementation is evaluated, the workflow
classifies the outcome as either an execution failure or an empirical
performance failure and routes the resulting feedback to the responsible
agent.

\paragraph{Debug loop: execution failures.}
If the generated strategy code cannot be executed because of a syntax, runtime, data-alignment, or interface error, the Strategy Evaluation Agent returns the error trace and relevant execution context to the Software Engineer. The Software Engineer repairs the implementation while attempting to preserve the natural-language strategy specification produced by the Quant Trader. The corrected code is then returned to the evaluator and executed again. This path modifies the implementation rather than the intended trading logic.

\paragraph{Reflect loop: empirical performance failures.}
If the implementation executes successfully but fails to satisfy the workflow's empirical acceptance criterion, the Strategy Evaluation Agent returns a diagnostic summary to the Quant Trader. The feedback may include profitability measures, metric deltas, drawdown behavior, trade characteristics, and sensitivity to observed market conditions. The Quant Trader uses this information to revise the strategy specification, for example by modifying filters, thresholds, entry or exit conditions, or risk controls. The revised specification is then translated into a new Python implementation by the Software Engineer and submitted for another backtest.

The distinction between the two paths prevents implementation errors from being treated as strategy-design failures. Code failures trigger engineering repair, whereas weak backtest results trigger explicit changes to the natural-language rule specification. Each rule version, code version, execution trace, and evaluation report is retained in the shared workflow state, providing a traceable record of how the candidate artifact changes across iterations.

The loop uses backtest outcomes as an execution-based refinement signal. A
revision may improve performance under the evaluated data and assumptions,
but convergence is not guaranteed.

\section{Experimental Setup}
\label{sec:exp}

\subsection{Assets and Data}
\label{sec:exp:assets}
We evaluate ATSG on 19 assets spanning major equity sectors, cryptocurrency, and commodities:
\textbf{Technology:} AAPL, MSFT, TSLA;
\textbf{Healthcare:} JNJ, PFE, MRK;
\textbf{Financials:} JPM, BAC, WFC;
\textbf{Energy:} XOM, CVX, SLB;
\textbf{Consumer Staples:} PG, KO, WMT;
\textbf{Crypto:} BTC-USD;
\textbf{Commodities:} GC=F (gold), CL=F (crude oil), LITM.AS (lithium).
We use end-of-day OHLCV market data at daily frequency spanning 2015-01-01 to 2025-06-01.

We report two evaluation settings.

\textbf{(i) Full-window (in-sample) evaluation:}
ATSG may use summaries computed from the entire 2015-01-01 to 2025-06-01 period when generating a strategy, and performance is evaluated on the same 2015-01-01 to 2025-06-01 window. This setting serves as an upper-bound sanity check rather than a deployable protocol.

\textbf{(ii) Out-of-sample evaluation:}
ATSG generates strategies using only the training window (2015-01-01 to 2024-01-01) and evaluates them unchanged on held-out data (2024-01-01 to 2025-06-01), as specified in Section~\ref{sec:exp:oos}.
In this setting, all computed summaries and any retrieved context are restricted to information available up to 2024-01-01 to avoid look-ahead bias.

\subsection{Baselines and Metrics}
\label{sec:exp:baselines}

For each asset, ATSG generates \(k=5\) candidate strategies. For each reported
metric, we identify the strongest value achieved among the executable ATSG
candidates and compare it with the corresponding values of the Momentum and SMA
baselines described below. Consequently, the strongest ATSG values reported for
different metrics may come from different candidates. The reported comparisons
therefore characterize metric-specific best-of-five performance rather than the
performance of one universally selected candidate or the expected performance
of a single generation.

Candidates that fail to produce an executable implementation are excluded from the financial comparison. Executable strategies that produce no trades are likewise excluded from metric-specific comparisons. A metric-level ATSG win is recorded when the strongest ATSG value is at least as good as the corresponding values of both baselines; ties are therefore counted as attaining the best value.

We compare ATSG against two standard heuristic baselines~\cite{exploringEfficientStrategies}. The \emph{Momentum} baseline takes a long position when the trailing 90-bar return is positive and a short position when it is negative. The \emph{Simple Moving Average (SMA)} baseline uses 50- and 200-bar moving averages, taking a long position when the 50-bar average is above the 200-bar average and a short position when it is below. These parameters are fixed across all assets and are not tuned separately for individual assets.

Financial performance is measured using four execution-derived metrics:
(i) normalized P\&L;
(ii) a trade-level Sharpe statistic;
(iii) normalized drawdown; and
(iv) trade-level accuracy.

Normalized P\&L is calculated as aggregate net P\&L divided by the sum of the absolute entry prices across all evaluated trades, expressed as a percentage. It therefore represents P\&L relative to gross capital deployed rather than a compounded portfolio return.

The trade-level Sharpe statistic is calculated from the percentage P\&L of individual trades as the mean trade return divided by its population standard deviation, scaled by the square root of the number of trades and assuming a zero risk-free rate. It is therefore a trade-level scaled statistic rather than an annualized
Sharpe ratio based on daily portfolio returns.

Normalized drawdown is based on the worst peak-to-trough decline in a unit-initialized cumulative P\&L curve, normalized by the maximum equity level reached during the backtest. Values closer to zero indicate smaller drawdowns. This implementation differs from conventional percentage maximum drawdown, which normalizes each decline by its corresponding running peak.

Trade-level accuracy is defined as the percentage of evaluated trades with strictly positive P\&L. Trades with zero P\&L are not counted as profitable.

Unless otherwise stated, all strategies are evaluated under the same simplified backtesting assumptions. The simulations exclude transaction costs, bid--ask spreads, slippage, market impact, financing costs, and short-borrowing constraints. The reported metrics should therefore be interpreted as gross performance under the evaluated assumptions rather than estimates of realizable trading returns.

\subsection{Out-of-sample Protocol}
\label{sec:exp:oos}

To evaluate temporal generalization, we use a chronological holdout split with no post-hoc strategy tuning:
\textbf{train:} 2015-01-01 to 2024-01-01; and
\textbf{test:} 2024-01-01 to 2025-06-01.

For each asset, ATSG generates, reflects on, debugs, and evaluates all \(k=5\)
candidate strategies using only the training period. Candidates that pass the
training-stage final-evaluation criterion have their natural-language strategy
specifications and corresponding Python implementations frozen and are
evaluated unchanged on the held-out test period. Candidates that do not pass
the training-stage criterion are not admitted to held-out evaluation.

The out-of-sample summary follows the same metric-specific best-of-five reporting procedure defined in Section~\ref{sec:exp:baselines}. For each metric, the strongest test-period value among the eligible frozen ATSG candidates is compared with the corresponding test-period values of the Momentum and SMA baselines. The reported results therefore measure whether the generated candidate set contains strategies that transfer to the held-out period, but they do not represent a deployable candidate-selection procedure based exclusively on training-period information.

All strategies operate in a causal backtesting setting: each simulated action may depend only on observations available before the corresponding execution. The action space is the discrete position direction
\(\{\text{long},\text{short},\text{flat}\}\), represented by positions
\(\{+1,-1,0\}\), respectively, with a fixed position size of one unit.

The experiment uses a single chronological holdout rather than rolling or walk-forward validation. It therefore examines performance on a future unseen period, but does not establish stability across multiple temporal splits or market regimes.

\subsection{Interpretability and Technical Outcomes}
\label{sec:exp:clarity}

Financial performance alone does not establish whether a generated strategy is understandable, internally coherent, or executable. We therefore report complementary interpretability and technical outcomes.

Two external LLM judges, Gemini 2.5 Pro and Claude 4, independently rate each natural-language strategy specification for rule clarity and internal consistency on a 1--5 scale. Both judges receive the same strategy artifact and evaluation rubric, without access to the other judge's assessment. The complete evaluation prompt and scoring criteria are provided in Appendix~\ref{app:llm-judge-prompt}. These scores are treated as structured external assessments of clarity and
internal consistency.

We additionally record:
(i) the number of reflection iterations performed before the strategy-refinement process terminates; and
(ii) candidate-level final-evaluation success, measured as the number of the five generated candidates that both execute successfully and achieve positive simulated gross P\&L.

Internal debugging and code-repair attempts are not counted as additional candidate generations. A candidate is counted as a final-evaluation success only when its generated implementation completes the backtest successfully and produces positive simulated gross P\&L.

Aggregate statistics are reported in Section~\ref{sec:results}, and full per-asset breakdowns appear in Tables~\ref{tab:loop_code_stats} and~\ref{tab:llm-judge-scores}.

\section{Results}
\label{sec:results}

\subsection{Aggregate Performance vs.\ Baselines}

In the full-window evaluation (2015-01-01--2025-06-01), ATSG achieves positive-P\&L coverage for all 19 assets: for every asset, at least one of the \(k=5\) generated candidates produces positive simulated gross P\&L over the evaluation window (Table~\ref{tab:results_summary}).

For the baseline comparisons, we follow the metric-specific best-of-five procedure defined in Section~\ref{sec:exp:baselines}. For each asset and reported metric, we identify the strongest value achieved among the executable ATSG candidates and compare it with the corresponding values of the Momentum and SMA baselines. Different ATSG candidates may therefore represent the same asset across different metric columns. A win is counted when the strongest ATSG value is at least as good as the values achieved by both baselines.

\begin{table*}[t]
\caption{
Aggregate metric-specific best-of-five results versus the Momentum and SMA
baselines across 19 assets. Higher values are better for the trade-level
Sharpe statistic, normalized P\&L, and trade-level accuracy, whereas values
closer to zero are better for normalized drawdown. For each asset and
metric, the strongest value among the executable ATSG candidates is compared
with both baselines. A win is counted when ATSG attains a value at least as
good as both baselines; ties therefore count as attaining the best value.
Executable strategies that produce no trades are excluded from
metric-specific comparisons. Positive-P\&L coverage denotes the number of
assets for which at least one evaluated ATSG candidate produces positive
simulated gross P\&L over the corresponding evaluation window. It is not a
baseline comparison.
}
\centering
\small
\begin{tabular}{lccccc}
\toprule
\textbf{Evaluation} &
\textbf{Positive-P\&L Coverage} &
\textbf{Sharpe} &
\textbf{Norm. DD} &
\textbf{Norm. P\&L} &
\textbf{Accuracy}\\
\midrule
Full-window (2015-01-01--2025-06-01)   & 19/19 & 14/19 & 14/19 & 9/19  & 8/19  \\
Out-of-sample (2024-01-01--2025-06-01) & 13/19 & 12/19 & 9/19  & 12/19 & 11/19 \\
\bottomrule
\end{tabular}
\label{tab:results_summary}
\end{table*}

In the full-window evaluation, at least one ATSG candidate attains a higher
trade-level Sharpe statistic than both baselines for 14/19 assets, while at
least one candidate attains a less severe normalized drawdown for 14/19
assets. The candidate set is less consistently dominant in normalized
P\&L, with wins for 9/19 assets, and trade-level accuracy, with wins for
8/19 assets.

These results indicate that the five-candidate ATSG workflow more frequently contains strategies that perform strongly on risk-adjusted metrics than strategies that dominate both baselines on normalized P\&L or trade-level win rate. The generation prompts do not explicitly instruct the LLM to favor aggressive or conservative strategies. Nevertheless, the observed pattern should not be interpreted as evidence that ATSG independently learned a general preference for risk aversion: the reported values are selected separately for each metric from five candidates and therefore represent optimistic, metric-specific coverage of the generated strategy set rather than the behavior of one consistently selected strategy.

\subsection{Out-of-sample Robustness}

We next evaluate the generated strategies under the chronological holdout protocol described in Section~\ref{sec:exp:oos}, using data from 2015-01-01 to 2024-01-01 for strategy generation and refinement and data from 2024-01-01 to 2025-06-01 for held-out evaluation. The strategy specifications and executable implementations are frozen before the test period, and no test-period results are used to revise their rules or parameters.

Positive-P\&L coverage decreases in the held-out period. At least one eligible
frozen ATSG candidate produces positive simulated gross P\&L for 13/19 assets.
Conversely, for 6/19 assets, none of the eligible frozen candidates produces
positive simulated gross P\&L. These assets are MSFT, PFE, MRK, WFC, PG, and
WMT (Table~\ref{tab:results_summary}).

Under the metric-specific best-of-five reporting procedure, at least one
eligible frozen ATSG candidate attains a trade-level Sharpe statistic at least as
high as both baselines for 12/19 assets. The corresponding count for
normalized drawdown decreases to 9/19. This reduction may reflect weaker
transfer of risk-control rules across changing market conditions, although
a single chronological split is insufficient to attribute the change to
particular regime shifts.

For normalized P\&L, the strongest ATSG candidate outperforms or ties both
baselines for 12/19 assets, while the corresponding count for trade-level
accuracy is 11/19. These results indicate that the candidate sets contain
strategies whose rule structures retain competitive performance on
previously unseen data without test-period rule revision.

The results remain optimistic in one important respect: the strongest ATSG
candidate is identified separately for each metric using held-out performance.
They therefore demonstrate metric-specific coverage within the eligible frozen
candidate set rather than the performance of a candidate that could have been
selected prospectively using training data alone. Evaluation across multiple
rolling or walk-forward splits, together with a training-only
candidate-selection rule, is required to assess temporal stability and
prospective deployability more rigorously.

\subsection{Qualitative Evidence of Asset-Specific Tailoring}
\label{sec:diversity}

To examine whether ATSG repeatedly emits a fixed strategy template, we inspect the executable full-window candidate with the highest trade-level Sharpe statistic for seven representative assets spanning different sectors and asset classes. The inspected candidates are AAPL-K3, JNJ-K4, WFC-K2, CVX-K1, PG-K4, BTC-USD-K2, and LITM.AS-K4. Table~\ref{tab:strategy_diversity} summarizes their signal families, principal parameters, and risk controls.

The resulting artifacts exhibit variation across indicator choice, look-back periods, entry filters, and volatility-scaling mechanisms. This analysis provides qualitative evidence consistent with asset-conditioned strategy generation. It does not, however, establish that the generated parameters are optimal for each asset or isolate which input---asset context, dataset summaries, or reflection feedback---caused the observed differences.

\begin{table*}[t]
  \caption{
  Qualitative variation among seven representative candidates with the highest trade-level Sharpe statistic from the full-window experiment. Each row summarizes the generated signal family, principal parameters, and risk controls. Variation across these artifacts is consistent with asset-conditioned generation, but is not a controlled ablation of the conditioning inputs. Abbreviations: MA = moving average; SMA = simple moving average; SL = stop-loss; TP = take-profit; ATR = average true range; MOM = momentum.
  }
  \label{tab:strategy_diversity}
  \centering
  \small
  \begin{tabular}{lllll}
    \toprule
    \textbf{Asset / Candidate} &
    \textbf{Sector or Class} &
    \textbf{Signal Family} &
    \textbf{Key Parameters} &
    \textbf{Risk Controls} \\
    \midrule
    AAPL-K3     & Technology & SMA crossover + volatility-scaled exits      & MA-20, \(\sigma\)-20     & SL \(1.5\sigma\), TP \(3\sigma\) \\
    JNJ-K4      & Healthcare & Dual-MA + volatility filter     & MA 20/50, \(\sigma\)-20  & SL \(1.5\sigma\), TP \(2\sigma\) \\
    WFC-K2      & Financials & SMA-20 mean-reversion           & SMA-20, \(\sigma\)-20    & SL \(2\sigma\), TP \(2\sigma\) \\
    CVX-K1      & Energy     & Trend + momentum                & SMA-50, MOM-5, ATR-14    & SL \(1.5\times\)ATR, TP \(2\times\)ATR \\
    PG-K4       & Staples    & Dual-MA + pull-back filter      & SMA 20/50, \(\sigma\)-14 & SL \(2\sigma\), TP \(2\sigma\) \\
    BTC-USD-K2  & Crypto     & Dual-MA + momentum              & MA 20/50, ATR-14         & SL \(1.5\times\)ATR, TP \(3\times\)ATR \\
    LITM.AS-K4  & Lithium    & Bollinger mean-reversion        & MA-20, \(\sigma\)-20     & SL \(1.5\sigma\), TP \(2.5\sigma\) \\
    \bottomrule
  \end{tabular}
\end{table*}

\paragraph{Indicator and signal-family variation.}
The inspected candidates use several distinct rule families. AAPL-K3 uses
an SMA-crossover rule with volatility-scaled exits, whereas LITM.AS-K4
uses band-based mean-reversion; JNJ-K4 and PG-K4 combine moving-average
logic with additional filters; and CVX-K1 and BTC-USD-K2 combine trend
and momentum signals. The volatility measure also differs across artifacts:
AAPL, JNJ, WFC, PG, and LITM.AS use rolling standard deviation, whereas
CVX and BTC-USD use ATR-based risk scaling. These examples demonstrate
variation among the generated strategies, but do not establish a universal
mapping between asset volatility and indicator selection.

\paragraph{Parameter and risk-control heterogeneity.}
The generated look-back periods include 5, 14, 20, and 50 bars, while stop-loss and take-profit multipliers range from \(1.5\sigma\) to \(3\sigma\), or from \(1.5\times\)ATR to \(3\times\)ATR. For example, BTC-USD-K2 uses an ATR-based take-profit distance of \(3\times\)ATR, whereas JNJ-K4 uses a \(2\sigma\) target. These differences are consistent with the asset narratives supplied to the generator, although the qualitative comparison does not demonstrate that the selected values are statistically optimal.

\paragraph{Entry filters and directional logic.}
The strategies also differ in their entry conditions and treatment of short positions. PG-K4 requires a pull-back before entering with the prevailing moving-average trend, CVX-K1 requires both trend and short-horizon momentum confirmation, and LITM.AS-K4 enters near Bollinger-band extremes. AAPL-K3, WFC-K2, and LITM.AS-K4 contain explicit long and short logic, while BTC-USD-K2 preserves symmetric directional rules despite a bullish contextual narrative. PG-K4 instead applies stronger moving-average reversal conditions to its short-side behavior.
Taken together, these examples show that ATSG did not emit an identical rule template across the inspected runs.

\FloatBarrier

\subsection{Technical Performance and Interpretability}

Beyond financial performance, we examine whether ATSG produces strategy artifacts that are understandable and executable. The two external LLM judges assign a mean clarity-and-consistency score of 3.53/5 across the 19 selected strategy artifacts listed in Table~\ref{tab:llm-judge-scores}. This value is above the midpoint of the evaluation scale, although the individual strategy averages range from 2.0 to 5.0 and the judges do not always agree.
The scores should therefore be interpreted as structured external assessments
of readability and internal coherence rather than as objective evidence that
the strategies are correct.

\begin{table*}[t]
\caption{
Clarity and internal-consistency scores assigned independently by
Gemini 2.5 Pro and Claude 4. Each row corresponds to the selected full-window
ATSG strategy artifact with the highest trade-level Sharpe statistic for one
asset. ``Avg.'' is the mean of the two judge scores for that artifact, and
``System Mean'' is the mean across all 38 individual judge assessments.
}
\label{tab:llm-judge-scores}
\centering
\small
\begin{tabular}{lccc}
\toprule
\textbf{Asset / Strategy} &
\textbf{Gemini} &
\textbf{Claude} &
\textbf{Avg.} \\
\midrule
AAPL-K3      & 4 & 4 & 4.0 \\
MSFT-K2      & 3 & 3 & 3.0 \\
TSLA-K2      & 4 & 4 & 4.0 \\

JNJ-K4       & 4 & 2 & 3.0 \\
PFE-K3       & 2 & 4 & 3.0 \\
MRK-K4       & 5 & 4 & 4.5 \\

JPM-K5       & 5 & 3 & 4.0 \\
BAC-K1       & 3 & 3 & 3.0 \\
WFC-K2       & 1 & 3 & 2.0 \\

XOM-K5       & 5 & 5 & 5.0 \\
CVX-K1       & 1 & 3 & 2.0 \\
SLB-K2       & 5 & 3 & 4.0 \\

PG-K4        & 1 & 5 & 3.0 \\
KO-K3        & 4 & 3 & 3.5 \\
WMT-K1       & 5 & 4 & 4.5 \\

BTC-USD-K2   & 3 & 3 & 3.0 \\

GC=F-K4      & 5 & 5 & 5.0 \\
CL=F-K2      & 1 & 3 & 2.0 \\
LITM.AS-K4   & 5 & 4 & 4.5 \\
\midrule
\textbf{System Mean} & -- & -- & \textbf{3.53} \\
\bottomrule
\end{tabular}
\end{table*}

The workflow also demonstrates partial but non-uniform final-evaluation success. Across assets, the recorded mean number of reflect--debug--retest iterations
is 1.50. Of the five candidates generated for each asset, 3.4 candidates pass the final evaluation on average, corresponding to a mean candidate-level pass rate of approximately \(68\%\) (Table~\ref{tab:loop_code_stats}). Passing requires both successful execution and positive simulated gross P\&L. The per-asset results vary substantially, from one successful candidate for some assets to all five for others.

\begin{table*}[t]
\caption{
Training-stage refinement outcomes for the candidates used in the
chronological out-of-sample experiment. ``Avg.\ Loop'' reports the
recorded mean number of reflect--debug--retest iterations for each asset.
``Final Passes'' is the number of candidates, out of \(k=5\), admitted to
held-out evaluation after executing successfully and achieving positive
simulated gross P\&L during training-stage evaluation.
}
\label{tab:loop_code_stats}
\centering
\small
\begin{tabular}{lcc}
\toprule
\textbf{Asset} &
\textbf{Avg. Loop} &
\textbf{Final Passes (of 5)} \\
\midrule
AAPL     & 1.00 & 5 \\
MSFT     & 2.00 & 2 \\
TSLA     & 1.00 & 5 \\
JNJ      & 1.50 & 4 \\
PFE      & 2.00 & 3 \\
MRK      & 1.00 & 1 \\
JPM      & 1.00 & 5 \\
BAC      & 1.80 & 5 \\
WFC      & 1.00 & 3 \\
XOM      & 1.00 & 4 \\
CVX      & 1.75 & 4 \\
SLB      & 1.40 & 5 \\
PG       & 2.00 & 1 \\
KO       & 3.50 & 2 \\
WMT      & 1.00 & 1 \\
BTC-USD  & 2.00 & 3 \\
GC=F     & 1.00 & 3 \\
CL=F     & 1.60 & 5 \\
LITM.AS  & 1.00 & 4 \\
\midrule
\textbf{Mean} & \textbf{1.50} & \textbf{3.4} \\
\bottomrule
\end{tabular}
\end{table*}

Taken together, these results indicate that ATSG can frequently transform
natural-language strategy specifications into inspectable executable
artifacts after a relatively small number of refinement iterations. The
generated rules, corresponding Python implementations, and evaluation
outputs provide the traceability needed to inspect rule-to-code
correspondence and detect inconsistencies. Representative artifacts are
provided in Appendix~\ref{app:example-artifacts}.

\clearpage

\section{Limitations}
\label{sec:limitations}

This study examines whether an off-the-shelf LLM, embedded in a tool-grounded agentic workflow, can synthesize inspectable and executable trading-strategy artifacts across heterogeneous assets. The complete ATSG synthesis process is not deterministic: repeated runs may produce different analysis plans, rule specifications, or implementations. Repeatability applies to the execution of a selected Python artifact for fixed data and backtesting assumptions. Several additional limitations constrain the interpretation of the results.

\paragraph{Market frictions and execution realism.}
The backtests exclude transaction costs, bid--ask spreads, slippage, market impact, latency, financing costs, short-borrowing constraints, and liquidity limitations. These frictions may materially reduce or eliminate apparent performance, particularly for high-turnover strategies and less liquid instruments. The action space is also simplified to
\(\{\text{long},\text{short},\text{flat}\}\) with a fixed position size of one unit. The reported results should therefore be interpreted as simulated gross performance under simplified assumptions rather than estimates of realizable net returns.

\paragraph{Metric-specific best-of-five reporting.}
For each asset and metric in the full-window evaluation, the reported
comparison uses the strongest value among five generated ATSG candidates.
Different candidates may therefore represent the same asset across the
trade-level Sharpe statistic, normalized drawdown, normalized P\&L, and
trade-level accuracy.

For the held-out evaluation, the same metric-specific procedure is applied
only among the eligible frozen candidates admitted after the training-stage
final evaluation. Consequently, the out-of-sample results identify the
strongest test-period value among those eligible candidates and should not be
interpreted as a prospectively deployable candidate-selection rule.

\paragraph{Temporal validation and backtesting assumptions.}
The evaluation uses a single chronological holdout period rather than rolling or walk-forward validation. Although the generated rules and implementations are frozen before held-out evaluation, one split cannot establish stability across multiple market regimes or determine whether the observed performance persists over time. 

\paragraph{Baseline and comparative scope.}
ATSG is compared with fixed Momentum and SMA rules because these baselines share its explicit, executable rule-based paradigm. They do not represent the full range of quantitative trading methods, including tuned technical-rule families, statistical forecasting models, tree-based predictors, deep-learning systems, or runtime LLM trading agents. The experiments therefore do not establish superiority over modern quantitative or machine-learning approaches.

\paragraph{Single-asset evaluation and portfolio effects.}
Each asset is evaluated independently. We do not study portfolio construction, cross-asset dependence, capital allocation, leverage, exposure constraints, or portfolio-level risk budgeting. The reported asset-level results therefore do not directly imply portfolio utility, where diversification and correlated drawdowns may substantially alter both risk and return.

\paragraph{Search efficiency and parameter optimization.}
ATSG explores the strategy-design space through candidate generation and reflective refinement, but it does not systematically optimize numerical parameters such as look-back windows, thresholds, or stop-loss and take-profit multipliers. The resulting strategies should therefore be viewed as generated candidate artifacts rather than solutions to an exhaustive optimization problem. More extensive tuning could improve in-sample performance, but would also increase computational cost and overfitting risk.

\paragraph{Component attribution and model dependence.}
The present evaluation measures the complete ATSG workflow and does not isolate the contribution of individual components such as external asset context, model-directed dataset summarization, multi-agent decomposition, or the reflection loop. The qualitative diversity analysis likewise cannot determine which conditioning input caused a particular strategy choice. Controlled ablations or comparisons with a single-agent workflow would be required to establish the incremental contribution of each component.

The generated artifacts also depend on the selected LLM, prompts, software libraries, and model versions. Results obtained with \texttt{GPT-o3-mini} may not transfer directly to other models or future releases. In addition, the clarity scores produced by Gemini 2.5 Pro and Claude 4 are subjective model-based assessments rather than validated human judgments.

\paragraph{Auditability does not imply correctness.}
ATSG exposes natural-language rules, executable code, execution traces, and evaluation results, making inconsistencies easier to identify. However, inspectability does not guarantee that the LLM's rationale is semantically correct, that the implementation perfectly preserves the stated intent, or that empirically successful behavior reflects a valid causal trading hypothesis. Backtesting can detect runtime failures and weak historical performance, but it cannot by itself establish correctness or future profitability.

\section{Future Work}
\label{sec:future-work}

\paragraph{Prospective candidate selection and stronger temporal validation.}
Future evaluations should replace metric-specific test-period selection with a prospective procedure in which one candidate is selected using training data alone and then evaluated unchanged on future observations. Reporting the complete distribution of outcomes across generated candidates---including means, variances, and failure rates---would further distinguish typical generation quality from best-of-\(k\) search effects. Rolling and walk-forward protocols across multiple market regimes would provide a stronger test of temporal stability than the single chronological holdout used in this study.

\paragraph{Bridging the research--production gap.}
Evaluation should incorporate explicit transaction costs, bid--ask spreads, slippage, financing costs, short-borrowing constraints, liquidity limits, and realistic execution timing. Regime-aware monitoring and post-deployment drift detection would help quantify how much simulated gross performance survives under operational constraints. Portfolio-level evaluation should additionally examine capital allocation, cross-asset dependence, exposure constraints, and portfolio drawdowns.

\paragraph{Component-wise evaluation and architectural simplification.}
Controlled ablations are needed to isolate the contribution of the Info Agent, model-directed dataset summarization, natural-language rule specification, and the reflect--debug--retest loop. A particularly important comparison is a single-agent workflow equipped with the same deterministic analysis and backtesting tools. Such experiments would clarify whether the multi-agent decomposition improves strategy quality, code reliability, traceability, or primarily software modularity.

\paragraph{Hybrid search: LLM generation with numerical optimization.}
ATSG's natural-language rule generation could be combined with genetic, Bayesian, or other derivative-free optimization methods for numerical parameters such as look-back periods, thresholds, and risk multipliers. This would enable a controlled study of the trade-off between stable, human-readable rule structures and aggressively optimized performance, while requiring explicit safeguards against overfitting.

\paragraph{Human-guided synthesis and evaluation.}
Practitioners could constrain indicator families, directional exposure, holding periods, turnover limits, or risk budgets while preserving the artifact-based workflow. Human experts should also evaluate rule clarity, rule-to-code consistency, and practical plausibility alongside LLM judges. Comparing expert and model assessments would provide a more reliable characterization of interpretability than automated ratings alone.

\paragraph{Model and prompt robustness.}
Future work should test ATSG across multiple foundation models, prompt formulations, random seeds, and software versions. Measuring variation in analysis plans, rule families, implementation success, and financial outcomes would characterize the stability of the synthesis process and determine whether the reported behavior depends strongly on \texttt{GPT-o3-mini} or on particular prompt choices.

\paragraph{Regime-aware simulation and multi-agent interaction.}
ATSG-generated strategies could be evaluated within heterogeneous market-simulation frameworks~\cite{LopezLira2025}. Studying how deterministic ATSG rules interact with market makers, heterogeneous investors, and runtime LLM agents may reveal vulnerabilities to emergent phenomena such as price bubbles, liquidity crises, crowded positioning, or correlated agent behavior that cannot be observed in independent single-asset backtests.

\section{Conclusion}

ATSG is designed to address three practical challenges in LLM-assisted
strategy synthesis: reasoning over historical datasets that exceed the model
context window, translating human-readable natural-language trading logic into
inspectable executable artifacts, and obtaining repeatable behavior without
invoking an LLM at trading time.

To address the context and numerical-reasoning limitations, ATSG separates
analysis specification from numerical execution. The Analysis Tutor identifies
which asset-specific time-series analyses should be computed, and the Data
Analysis / Execution Agent generates and runs the corresponding Python code
over the complete historical OHLCV dataset. The resulting summary artifact
contains distributional characteristics, volatility measures, autocorrelation
statistics, and tail-risk proxies that are supplied to the Quant Trader as
data-grounded inputs for strategy synthesis. The numerical values are therefore
produced through program execution rather than unsupported LLM arithmetic.

ATSG also exposes the path from the human-readable natural-language strategy
specification to observed execution. Each candidate includes a strategy
specification, corresponding Python implementation, execution traces, and a
backtest report. Preserving these artifacts supports human inspection,
debugging, modification, and detection of inconsistencies between the stated
rules and their implementation.

Reliability is supported through the reflect--debug--retest loop.
Implementation failures are returned to the Software Engineer for code repair,
whereas executable but empirically weak strategies are returned to the Quant
Trader for explicit revision of the rule specification. Backtesting therefore
serves as an execution-based feedback signal that can expose runtime failures
and poor performance under the evaluated assumptions.

Finally, ATSG uses the LLM during artifact synthesis rather than during
trading-time decision-making. The overall synthesis process may produce
different artifacts across repeated runs. Once a particular strategy
implementation has been generated, however, its execution is repeatable for a
fixed evaluation dataset and backtesting configuration without further LLM
calls.

Across 19 assets, the five-candidate ATSG workflow frequently contains
strategies that outperform fixed Momentum and SMA baselines under the
simplified evaluation protocol. In the full-window experiment, the ATSG
candidate set attains the best trade-level Sharpe statistic and the least
severe normalized drawdown for 14/19 assets. In the held-out period, the
frozen candidate sets attain the best trade-level Sharpe statistic for
12/19 assets, normalized P\&L for 12/19 assets, normalized drawdown for
9/19 assets, and trade-level accuracy for 11/19 assets. These values
represent metric-specific candidate-set coverage under the best-of-five
reporting procedure. Different eligible frozen candidates may supply the
strongest result for different metrics in the held-out period. They should
therefore not be interpreted as the prospective performance of one candidate
selected using training information alone.

The generated artifacts also exhibit measurable technical and interpretability properties. External LLM judges assign an average clarity-and-consistency score of 3.53/5 across the selected strategy specifications. The recorded mean loop count is 1.50, while 3.4 of five generated candidates per asset pass the final evaluation on average. 
These outcomes indicate that ATSG can often translate LLM-generated strategy reasoning into inspectable and testable code.

Overall, the study demonstrates the feasibility of an artifact-first approach to LLM-assisted strategy synthesis. By grounding language-model reasoning in computed dataset summaries, delegating numerical operations to executable tools, and preserving natural-language rules, code, traces, and evaluation results as first-class outputs, ATSG makes generated strategies easier to inspect, reproduce, debug, and modify. The results do not establish deployment-ready profitability or superiority over modern quantitative methods, but position ATSG as a complementary design-time alternative to runtime LLM trading agents, with traceability and repeatable artifact execution as its primary objectives.

\clearpage

\bibliographystyle{ACM-Reference-Format}
\bibliography{refs}

\clearpage
\appendix

\section{Representative ATSG Artifact Chain}
\label{app:example-artifacts}

We include representative outputs from the intermediate artifacts produced by
ATSG for a single asset (AAPL), illustrating the pipeline from context
grounding through evaluation. Because of space constraints, excerpts are
presented where indicated rather than the complete artifacts.

Figure~\ref{fig:artifact-asset-context} shows an excerpt of the asset-context
narrative produced by the Info Agent.

\begin{figure*}[t]
\centering
\caption{Example artifact: Asset context (excerpt).}
\Description{An excerpt describing Apple's sector, stock-market profile, overall risk level, and qualitative risks including regulation, competition, supply-chain disruption, and macroeconomic fluctuations.}
\label{fig:artifact-asset-context}
\begin{minipage}{0.96\textwidth}
\small
\begin{Verbatim}[breaklines=true,breakanywhere=true,breaksymbolleft={},fontsize=\small]
Asset: Apple Inc. (AAPL)
Sector: Technology (Consumer Electronics and Technology Industry)
Market profile: Publicly traded on NASDAQ (US equities); generally considered low-to-moderate risk due to large market capitalization.
Qualitative risks: Regulatory scrutiny, competitive pressures, supply chain challenges, macroeconomic fluctuations.
\end{Verbatim}
\end{minipage}
\end{figure*}

\begin{figure*}[t]
\centering
\caption{
Representative artifact: Analysis plan for AAPL, candidate behaviors,
research questions, and selected procedures (excerpt).
}
\Description{
The first excerpt of the Analysis Tutor output for Apple. It ranks candidate
statistical behaviors, identifies the selected behaviors, formulates four
research questions, and specifies descriptive-statistics and volatility
analyses together with their requested outputs and downstream uses.
}
\label{fig:artifact-analysis-plan-part1}
\begin{minipage}{0.96\textwidth}
\small
\begin{Verbatim}[
    breaklines=true,
    breakanywhere=true,
    breaksymbolleft={},
    fontsize=\small
]
Analysis plan: Apple Inc. (AAPL)

Candidate statistical behaviors and relevance:
  Volatility:                          5/5
  Trend / central tendency:           5/5
  Stationarity:                       4/5
  Autocorrelation:                    4/5
  Distributional characteristics:    4/5
  Cyclicality:                        3/5

Selected behaviors:
  - Volatility
  - Trend / central tendency
  - Stationarity
  - Autocorrelation
  - Distributional characteristics

Research questions:
  1. How does the global dispersion of the asset's price and
     return series behave?
  2. What are the central-tendency and dispersion characteristics
     of the closing-price distribution?
  3. Are the statistical properties of the return series
     consistent over the complete period?
  4. What dependencies appear in the return series at lags 1-5?

Selected analytical procedures:

  1. Descriptive Statistics
     Purpose:
       Summarize the global level, spread, and distributional
       characteristics of closing prices.

     Requested outputs:
       - Mean and median
       - Standard deviation and variance
       - Minimum and maximum
       - 25th, 50th, and 75th percentiles
       - Skewness and kurtosis

     Downstream use:
       Provide the strategy-generation stage with a compact profile
       of typical price levels, dispersion, asymmetry, and tail shape.

  2. Volatility Analysis
     Purpose:
       Quantify global fluctuations using the standard deviation of
       log returns.

     Requested computation:
       log_return[t] = log(Close[t] / Close[t-1])

     Requested output:
       - Standard deviation of the cleaned log-return series

     Downstream use:
       Supply a scale-independent indicator of the overall magnitude
       of return fluctuations.
\end{Verbatim}
\end{minipage}
\end{figure*}

\begin{figure*}[t]
\centering
\caption{
Representative artifact: Analysis plan for AAPL, continued from
Figure~\ref{fig:artifact-analysis-plan-part1}, covering autocorrelation
analysis, procedure selection, and execution requirements (excerpt).
}
\Description{
The second excerpt of the Analysis Tutor output for Apple. It specifies the
autocorrelation analysis and requested lags, records the decision to retain
three analytical procedures while excluding a formal stationarity test, and
defines the deterministic execution requirements for the analysis stage.
}
\label{fig:artifact-analysis-plan-part2}
\begin{minipage}{0.96\textwidth}
\small
\begin{Verbatim}[
    breaklines=true,
    breakanywhere=true,
    breaksymbolleft={},
    fontsize=\small
]
  3. Autocorrelation Analysis
     Purpose:
       Measure the linear dependency between current and lagged
       log returns.

     Requested outputs:
       - Autocorrelation at lags 1, 2, 3, 4, and 5

     Downstream use:
       Identify whether short-lag return dependencies are present
       before selecting trend-following or mean-reversion logic.

Procedure-selection decision:
  - Retain Descriptive Statistics, Volatility Analysis, and
    Autocorrelation Analysis.
  - Exclude the optional formal stationarity test because it
    introduces additional time-dependent assumptions and aggregation
    choices beyond the selected global analysis scope.

Execution requirements:
  - Execute all calculations deterministically over the complete
    historical dataset.
  - Use vectorized and index-safe operations.
  - Remove missing or infinite values created by return calculations.
  - Return machine-readable metrics for downstream strategy synthesis.
  - Do not introduce trading decisions or forecasting logic during
    the analysis stage.
\end{Verbatim}
\end{minipage}
\end{figure*}

Figures~\ref{fig:artifact-analysis-plan-part1}
and~\ref{fig:artifact-analysis-plan-part2} show the Analysis Tutor's
selection of three complementary analytical procedures rather than passing
the raw historical series directly to the strategy-generation stage. The
requested computations were subsequently implemented and executed over the
complete dataset. Figure~\ref{fig:artifact-dataset-summary} shows the
resulting numerical summary, including the requested price-distribution
statistics, log-return volatility, and autocorrelation coefficients at lags
one through five.

\begin{figure*}[t]
\centering
\caption{Example artifact: Dataset summary (excerpt).}
\Description{An excerpt of summary statistics for Apple's closing prices, including measures of central tendency, dispersion, range, distribution shape, log-return volatility, and autocorrelation at lags one through five.}
\label{fig:artifact-dataset-summary}
\begin{minipage}{0.96\textwidth}
\small
\begin{Verbatim}[breaklines=true,breakanywhere=true,breaksymbolleft={},fontsize=\small]
Dataset summary: Global statistical profile of closing prices

Prices:
  Mean:   94.06
  Median: 64.52
  Std:    65.58
  Var:    4300.61
  Min:    20.65
  Max:    258.40
  P25:    35.30
  P75:    150.55

Distribution shape:
  Skewness:  0.503
  Kurtosis: -1.144

Returns and dependency:
  Volatility (std of log returns): 0.01793
  Autocorr lag 1: -0.06618
  Autocorr lag 2: -0.00628
  Autocorr lag 3: -0.02101
  Autocorr lag 4: -0.00564
  Autocorr lag 5:  0.03346
\end{Verbatim}
\end{minipage}
\end{figure*}

\begin{figure*}[t]
\centering
\caption{Example artifact: Strategy specification (excerpt).}
\Description{An excerpt specifying an Apple mean-reversion strategy, including the observed price statistics, rationale for the chosen metrics, moving-average and Bollinger-band indicators, causal long and short entry rules, and volatility-scaled stop-loss and take-profit exits.}
\label{fig:artifact-strategy-spec}
\begin{minipage}{0.96\textwidth}
\small
\begin{Verbatim}[breaklines=true,breakanywhere=true,breaksymbolleft={},fontsize=\small]
Strategy specification (AAPL)

Observed characteristics (from dataset summary):
  Price range: 20.65 to 258.40
  Central tendency: mean 94.06, median 64.52
  Dispersion: std 65.58
  Log-return volatility: 0.01793
  Shape: skew 0.503, kurtosis -1.144
  Serial dependence: autocorrelation near zero for lags 1-5

Rationale (metric usage):
  - Mean/median: characterize typical price levels (median is more robust to extremes).
  - Log-return volatility: used as a scale-invariant risk proxy for dynamic thresholds.
  - Skewness/kurtosis: used as coarse tail-shape indicators.
  - Autocorrelation: near-zero values discourage naive momentum rules.

Chosen rule family:
  Mean-reversion around a short moving average with band-based extremes.

Indicators (non-forward-looking):
  - SMA(20) of Close
  - Std(20) of Close
  - Bollinger bands: SMA(20) ± 2*Std(20)

Decision logic (entry/exit; one unit position; causal):
  Let SMA20 = mean(Close[t-19...t])
      Std20 = std(Close[t-19...t])
      Lower = SMA20 - 2*Std20
      Upper = SMA20 + 2*Std20

  Long entry:
    if Close[t] > SMA20 AND Close[t-1] <= SMA20 AND Close[t] > Lower

  Short entry:
    if Close[t] < SMA20 AND Close[t-1] >= SMA20 AND Close[t] < Upper

Risk controls (volatility-scaled, based on Std20):
  Stop-loss: 1.5*Std20
  Take-profit: 3.0*Std20

  Long exit:
    Close[t] < entry_price - 1.5*Std20   OR   Close[t] > entry_price + 3.0*Std20

  Short exit:
    Close[t] > entry_price + 1.5*Std20   OR   Close[t] < entry_price - 3.0*Std20
\end{Verbatim}
\end{minipage}
\end{figure*}

\begin{figure*}[t]
\centering
\caption{Example artifact: Execution implementation (excerpt).}
\Description{A Python code excerpt implementing the Apple strategy by
computing rolling price statistics, detecting long and short signals,
applying stop-loss and take-profit conditions, reversing positions on
opposing signals, and returning the recorded positions.}
\label{fig:artifact-exec-impl}
\begin{minipage}{0.96\textwidth}
\small
\begin{Verbatim}[breaklines=true,breakanywhere=true,breaksymbolleft={},fontsize=\small]
import pandas as pd

# Strategy: 20-day SMA & Bollinger bands
# Risk: SL = 1.5*Std20, TP = 3.0*Std20
# Behavior: close position on SL/TP or opposite signal ("instant flip" via close then re-open)
def run_strategy(asset_data: pd.DataFrame) -> list:
    positions, open_pos = [], None
    asset_data = asset_data.sort_values(by="Date").reset_index(drop=True)

    for i in range(19, len(asset_data)):
        window = asset_data['Close'].iloc[i-19:i+1]
        sma, std = window.mean(), window.std()
        c_close, p_close = asset_data.loc[i, 'Close'], asset_data.loc[i-1, 'Close']

        # Entry signals
        go_long  = (c_close > sma >= p_close) and (c_close > sma - 2*std)
        go_short = (c_close < sma <= p_close) and (c_close < sma + 2*std)

        # Exit & reversal logic
        if open_pos:
            is_long = open_pos.position_type == 'long'
            sl = (c_close < open_pos.entry_price - 1.5*std) if is_long else (c_close > open_pos.entry_price + 1.5*std)
            tp = (c_close > open_pos.entry_price + 3.0*std) if is_long else (c_close < open_pos.entry_price - 3.0*std)
            flip = go_short if is_long else go_long

            if sl or tp or flip:
                open_pos.exit_price = c_close
                positions.append(open_pos)
                open_pos = None

        if not open_pos:
            if go_long:
                open_pos = Position(position_type='long', entry_price=c_close)
            elif go_short:
                open_pos = Position(position_type='short', entry_price=c_close)

    if open_pos:
        positions.append(open_pos)

    return positions
\end{Verbatim}
\end{minipage}
\end{figure*}

Figure~\ref{fig:artifact-strategy-spec} presents an excerpt of the AAPL-K3
natural-language strategy specification.
Figure~\ref{fig:artifact-exec-impl} presents an abridged excerpt of the
corresponding executable implementation for readability.
Table~\ref{tab:aapl-rule-code-traceability} links selected elements of the
natural-language specification to their corresponding implementation in the
generated Python artifact. The table is derived from the complete AAPL-K3
strategy specification and implementation artifacts, so it includes selected
identifiers and operational details that are not reproduced in the abridged
implementation figure. This mapping supports inspection of rule-to-code
correspondence and identification of specific discrepancies or ambiguities.

\begin{table*}[t]
\caption{
Representative rule-to-code traceability for AAPL-K3. Each row maps a
natural-language strategy requirement to the corresponding generated Python
logic and records an implementation-level observation that can be verified
directly from the artifacts.
}
\label{tab:aapl-rule-code-traceability}
\centering
\small
\begin{tabular}{p{4.3cm}p{6.3cm}p{5.2cm}}
\toprule
\textbf{Natural-language specification} &
\textbf{Generated implementation} &
\textbf{Traceability observation} \\
\midrule

Use a 20-day simple moving average and 20-day rolling standard deviation,
computed using information available up to the current decision point. &
\texttt{window = asset\_data['Close'].iloc[i-19:i+1]}

\texttt{SMA20 = window.mean()}

\texttt{stdev20 = window.std()} &
The code uses exactly 20 closing-price observations, including the current
observation, and begins evaluation at index 19. No observations after the
current index are referenced. \\

\addlinespace[4pt]

Compute lower and upper Bollinger Bands at two rolling standard deviations
from the 20-day moving average. &
\texttt{lowerBand = SMA20 - (2 * stdev20)}

\texttt{upperBand = SMA20 + (2 * stdev20)} &
The specified band definitions are implemented directly. However, the band
conditions do not further restrict the entry rules because a price above
the SMA is necessarily above the lower band, and a price below the SMA is
necessarily below the upper band when the standard deviation is
non-negative. \\

\addlinespace[4pt]

Enter a long position when the current closing price crosses above the
20-day moving average and remains above the lower Bollinger Band. &
\texttt{current\_close > SMA20}

\texttt{previous\_close <= SMA20}

\texttt{current\_close > lowerBand} &
The three stated long-entry conditions are preserved. The implementation
compares both the current and previous closing prices with the
\emph{current} value of \texttt{SMA20}; it does not compare the previous
closing price with the previous day's moving average. \\

\addlinespace[4pt]

Enter a short position when the current closing price crosses below the
20-day moving average and remains below the upper Bollinger Band. &
\texttt{current\_close < SMA20}

\texttt{previous\_close >= SMA20}

\texttt{current\_close < upperBand} &
The three stated short-entry conditions are preserved. As with the long
rule, the crossing condition is evaluated relative to the current moving
average rather than two successive moving-average values. \\

\addlinespace[4pt]

For a long position, exit when price falls more than
\(1.5\) rolling standard deviations below the entry price. For a short
position, exit when price rises by the same amount. &
Long:

\texttt{current\_close <}

\texttt{open\_position.entry\_price}

\texttt{\quad - 1.5 * stdev20}

Short:

\texttt{current\_close >}

\texttt{open\_position.entry\_price}

\texttt{\quad + 1.5 * stdev20} &
The stop-loss directions and multiplier correspond to the specification.
The threshold is recalculated using the rolling standard deviation at the
current exit-evaluation point rather than fixing volatility at entry. \\

\addlinespace[4pt]

For a long position, take profit when price rises more than
\(3.0\) rolling standard deviations above the entry price. For a short
position, take profit when price falls by the same amount. &
Long:

\texttt{current\_close >}

\texttt{open\_position.entry\_price}

\texttt{\quad + 3.0 * stdev20}

Short:

\texttt{current\_close <}

\texttt{open\_position.entry\_price}

\texttt{\quad - 3.0 * stdev20} &
The take-profit directions and multiplier correspond to the specification.
As with the stop-loss rule, the exit distance changes over time because it
uses the current rolling standard deviation. \\

\addlinespace[4pt]

Close an existing position when its stop-loss or take-profit condition is
met. &
For each position type:

\texttt{if condition\_stop\_loss or}

\texttt{\quad condition\_take\_profit ...:}

\texttt{\quad open\_position.exit\_price =}

\texttt{\qquad current\_close}

\texttt{\quad open\_position.exit\_time =}

\texttt{\qquad current\_date} &
The implementation records the exit price and date before adding the
completed position to the returned position list. \\

\addlinespace[4pt]

Reverse direction when an opposing entry signal occurs while a position is
open. &
A short signal closes an open long and immediately creates a short
\texttt{Position}; a long signal performs the symmetric operation for an
open short. &
Same-iteration reversal is explicitly implemented. This operational detail
is described in the Software Engineer's implementation plan, although it is
not defined as a separate function in the Quant Trader pseudocode. \\

\addlinespace[4pt]

Use one active long or short position at a time. &
The implementation maintains a single
\texttt{open\_position} object and creates positions with
\texttt{position\_type='long'} or
\texttt{position\_type='short'}. &
The state structure prevents simultaneous long and short positions and
implements the intended discrete directional action space. \\

\bottomrule
\end{tabular}
\end{table*}

\begin{figure*}[t]
\centering
\caption{Example artifact: Evaluation report (excerpt).}
\Description{An excerpt of the Apple strategy's raw backtest report showing
aggregate and direction-specific trade counts, aggregate net P\&L,
trade-level Sharpe statistics, absolute P\&L drawdowns, extreme trades, and
trade-duration and win-loss statistics.}
\label{fig:artifact-eval-report}
\begin{minipage}{0.96\textwidth}
\small
\begin{Verbatim}[breaklines=true,breakanywhere=true,breaksymbolleft={},fontsize=\small]
Backtest performance summary
  Total trades: 203.0
  Trade accuracy (P&L > 0): 34.98%
  Aggregate net P&L: 142.45
  Average P&L per trade: 0.70 (0.82% avg return percentage)
  Profit factor (gross profit / gross loss): 1.59
  Expectancy: 0.701719
  Trade-level Sharpe statistic: 2.36
  Maximum drawdown (absolute P&L): -31.56

By position type

  Long:
    Trades: 103.0
    Trade accuracy (P&L > 0): 38.83%
    Aggregate net P&L: 128.26
    Average P&L: 1.25 (1.51% avg return percentage)
    Profit factor: 2.17
    Trade-level Sharpe statistic: 3.01
    Largest winning trade: 25.40
    Maximum drawdown (absolute P&L): -22.06

  Short:
    Trades: 100.0
    Trade accuracy (P&L > 0): 31.00%
    Aggregate net P&L: 14.19
    Average P&L: 0.14 (0.12% avg return percentage)
    Profit factor: 1.11
    Trade-level Sharpe statistic: 0.25
    Largest losing trade: -11.08
    Maximum drawdown (absolute P&L): -34.76

Trade duration and win/loss characteristics
  Avg bars in winning trades: 16.15
  Avg bars in losing trades: 5.45
  Avg win / avg loss (absolute): 2.95
\end{Verbatim}
\end{minipage}
\end{figure*}

\clearpage

\section{Full-Window Per-Asset Results}
\label{app:full-window-results}

The following tables report the full-window results for the Momentum and
SMA baselines together with the available ATSG candidates. ``Sharpe''
denotes the trade-level Sharpe statistic defined in
Section~\ref{sec:exp:baselines}. ``Norm.\ DD'' and ``Norm.\ P\&L'' denote
normalized drawdown and normalized P\&L, respectively. Higher values are
better for Sharpe, accuracy, and normalized P\&L, whereas values closer to
zero are better for normalized drawdown.

For each asset and metric, boldface identifies the strongest value across
the reported ATSG candidates and both baselines. Different ATSG candidates
may therefore provide the strongest result for different metrics. Only
candidates with recorded results in the original full-window evaluation
export are included; an absent candidate identifier indicates that no
corresponding result row was available in that export.

\begin{table*}[t]
\caption{Full-window results for technology assets.}
\label{tab:full-window-technology}
\centering
\small
\begin{tabular}{
    l
    l
    S[table-format=-2.4]
    S[table-format=-5.4]
    S[table-format=3.4]
    S[table-format=-2.4]
}
\toprule
\textbf{Asset} &
\textbf{Strategy} &
\textbf{Sharpe} &
\textbf{Norm. DD\,(\%)} &
\textbf{Accuracy\,(\%)} &
\textbf{Norm. P\&L\,(\%)} \\
\midrule
AAPL & SMA       & 0.9148 &  -64.7000 & 44.4444 & \textbf{6.2874} \\
     & Momentum  & 0.1439 & -226.3996 & \textbf{49.3671} & -1.1082 \\
     & AAPL-K1   & 0.8812 &  -81.7396 & 34.7458 & 0.1816 \\
     & AAPL-K2   & 1.6374 &  -29.5998 & 41.4847 & 0.5367 \\
     & AAPL-K3   & \textbf{2.3640} & \textbf{-21.9989} & 34.9754 & 0.7614 \\
     & AAPL-K4   & 1.3036 &  -48.8680 & 32.9670 & 0.4775 \\
     & AAPL-K5   & 1.2494 &  -53.7113 & 46.8468 & 0.8584 \\
\midrule
MSFT & SMA       & \textbf{1.7153} & \textbf{-13.3201} & 50.0000 & \textbf{19.9018} \\
     & Momentum  & 1.5303 &  -61.2548 & \textbf{58.2278} & 0.6432 \\
     & MSFT-K2   & 0.3124 & -108.1544 & 34.2318 & 0.0006 \\
\midrule
TSLA & SMA       & 0.9355 &  -85.4442 & 22.2222 & \textbf{11.9573} \\
     & Momentum  & 0.9808 & -106.2827 & \textbf{48.1013} & 1.8843 \\
     & TSLA-K1   & 1.5683 &  -50.0855 & 40.2439 & 1.9964 \\
     & TSLA-K2   & \textbf{1.8089} & \textbf{-23.5199} & 39.7590 & 2.1070 \\
     & TSLA-K3   & 0.7732 &  -66.8207 & 47.2362 & 1.0379 \\
     & TSLA-K4   & 1.0949 &  -43.5041 & 39.7129 & 2.0167 \\
     & TSLA-K5   & 1.2471 &  -51.3753 & 38.9222 & 1.9044 \\
\bottomrule
\end{tabular}
\end{table*}

\begin{table*}[t]
\caption{Full-window results for healthcare assets.}
\label{tab:full-window-healthcare}
\centering
\small
\begin{tabular}{
    l
    l
    S[table-format=-2.4]
    S[table-format=-5.4]
    S[table-format=3.4]
    S[table-format=-2.4]
}
\toprule
\textbf{Asset} &
\textbf{Strategy} &
\textbf{Sharpe} &
\textbf{Norm. DD\,(\%)} &
\textbf{Accuracy\,(\%)} &
\textbf{Norm. P\&L\,(\%)} \\
\midrule
JNJ & SMA       & -2.0469 &  -937.5834 & 15.0000 & -4.8166 \\
    & Momentum  & -1.8082 & -1828.5326 & \textbf{43.0380} & -1.1520 \\
    & JNJ-K1    &  0.5786 &   -97.5402 & 24.2308 & 0.1544 \\
    & JNJ-K2    &  0.1487 &  -128.0676 & 26.2500 & \textbf{0.1664} \\
    & JNJ-K3    & -0.0352 &  -436.2489 & 35.3474 & 0.0217 \\
    & JNJ-K4    & \textbf{0.8600} & \textbf{-65.5779} & 32.0210 & 0.1395 \\
    & JNJ-K5    & -0.0796 &  -283.3403 & 35.7759 & 0.0157 \\
\midrule
PFE & SMA       & -0.6828 &  -599.8003 & 16.6667 & -2.2328 \\
    & Momentum  & -1.3773 & -2328.1215 & 44.3038 & -1.0208 \\
    & PFE-K1    &  1.0156 &   -78.8186 & 45.7447 & 0.2961 \\
    & PFE-K3    & \textbf{1.6431} & \textbf{-22.9012} & 35.0598 & \textbf{0.3872} \\
    & PFE-K4    &  0.5043 &   -58.8077 & \textbf{47.7401} & 0.0346 \\
    & PFE-K5    &  1.2211 &   -23.2746 & 29.6919 & 0.3600 \\
\midrule
MRK & SMA       & \textbf{0.4991} &  -84.5561 & 50.0000 & \textbf{3.5519} \\
    & Momentum  & 0.3100 & -148.9692 & \textbf{51.8987} & 0.0471 \\
    & MRK-K3    & -0.1890 & -102.7306 & 45.4545 & 0.0177 \\
    & MRK-K4    & 0.2766 & \textbf{-48.4726} & 40.0000 & 0.6304 \\
\bottomrule
\end{tabular}
\end{table*}

\begin{table*}[t]
\caption{Full-window results for financial assets.}
\label{tab:full-window-financials}
\centering
\small
\begin{tabular}{
    l
    l
    S[table-format=-2.4]
    S[table-format=-5.4]
    S[table-format=3.4]
    S[table-format=-2.4]
}
\toprule
\textbf{Asset} &
\textbf{Strategy} &
\textbf{Sharpe} &
\textbf{Norm. DD\,(\%)} &
\textbf{Accuracy\,(\%)} &
\textbf{Norm. P\&L\,(\%)} \\
\midrule
JPM & SMA       & 0.8753 & -39.4312 & 40.0000 & \textbf{15.3455} \\
    & Momentum  & \textbf{1.0110} & \textbf{-35.7625} & \textbf{55.6962} & 1.3252 \\
    & JPM-K1    & 0.3115 & -58.9914 & 42.1429 & 0.2210 \\
    & JPM-K3    & 0.1613 & -82.6724 & 27.8195 & 0.0796 \\
    & JPM-K4    & 0.2947 & -81.8898 & 39.8773 & 0.2381 \\
    & JPM-K5    & 0.6943 & -63.4855 & 30.9701 & 0.1436 \\
\midrule
BAC & SMA       & 0.1102 & -238.6895 & 35.2941 & 0.2847 \\
    & Momentum  & -0.0793 & -177.1313 & 53.1646 & -0.2398 \\
    & BAC-K1    & \textbf{1.4969} & -44.4107 & 25.1208 & \textbf{0.4814} \\
    & BAC-K2    & 0.5013 & -176.2790 & 52.9412 & 0.1649 \\
    & BAC-K3    & 1.3954 & \textbf{-29.8495} & \textbf{53.5354} & 0.1534 \\
    & BAC-K4    & 0.1794 & -166.7177 & 32.9949 & 0.1312 \\
    & BAC-K5    & -0.0530 & -163.1965 & 34.0426 & 0.0083 \\
\midrule
WFC & SMA       & -0.5529 & -1439.8673 & 26.3158 & -3.0219 \\
    & Momentum  & -0.3132 & -207.9746 & 48.1013 & -0.6591 \\
    & WFC-K1    & 0.3129 & -102.5661 & 30.9524 & 0.1530 \\
    & WFC-K2    & \textbf{2.0437} & \textbf{-25.3968} & \textbf{55.7692} & \textbf{0.9257} \\
    & WFC-K3    & 1.1089 & -51.1226 & 31.0954 & 0.2316 \\
    & WFC-K4    & 0.1024 & -128.1878 & 35.6061 & 0.0935 \\
    & WFC-K5    & 0.9019 & -55.4922 & 26.4286 & 0.3099 \\
\bottomrule
\end{tabular}
\end{table*}

\begin{table*}[t]
\caption{Full-window results for energy assets.}
\label{tab:full-window-energy}
\centering
\small
\begin{tabular}{
    l
    l
    S[table-format=-2.4]
    S[table-format=-5.4]
    S[table-format=3.4]
    S[table-format=-2.4]
}
\toprule
\textbf{Asset} &
\textbf{Strategy} &
\textbf{Sharpe} &
\textbf{Norm. DD\,(\%)} &
\textbf{Accuracy\,(\%)} &
\textbf{Norm. P\&L\,(\%)} \\
\midrule
XOM & SMA       & 0.2906 & -165.1654 & 17.6471 & -1.9538 \\
    & Momentum  & -0.7961 & -500.4234 & 44.3038 & -1.2639 \\
    & XOM-K1    & 0.4313 & -79.7039 & 28.2383 & 0.0655 \\
    & XOM-K3    & 0.2927 & -83.7445 & 39.8524 & 0.0303 \\
    & XOM-K4    & 0.2981 & \textbf{-52.9643} & 33.3333 & 0.1452 \\
    & XOM-K5    & \textbf{1.8439} & -68.5725 & \textbf{48.4375} & \textbf{0.9490} \\
\midrule
CVX & SMA       & 0.4041 & -123.2899 & 26.6667 & -1.2026 \\
    & Momentum  & -0.5676 & -248.5421 & 46.8354 & -0.8892 \\
    & CVX-K1    & \textbf{2.2642} & \textbf{-17.6555} & 46.1832 & \textbf{0.6114} \\
    & CVX-K2    & 0.1656 & -63.0006 & \textbf{50.0000} & 0.3487 \\
\midrule
SLB & SMA       & -0.3084 & -500.3556 & 41.6667 & -3.3495 \\
    & Momentum  & -1.4922 & -2933.6764 & \textbf{45.5696} & -2.0695 \\
    & SLB-K2    & \textbf{1.4811} & -50.5030 & 38.7097 & 0.4605 \\
    & SLB-K3    & 1.1784 & \textbf{-31.3498} & 28.7938 & \textbf{0.5159} \\
    & SLB-K5    & 0.5996 & -79.9143 & 28.7719 & 0.1925 \\
\bottomrule
\end{tabular}
\end{table*}

\begin{table*}[t]
\caption{Full-window results for consumer-staples assets.}
\label{tab:full-window-consumer-staples}
\centering
\small
\begin{tabular}{
    l
    l
    S[table-format=-2.4]
    S[table-format=-5.4]
    S[table-format=3.4]
    S[table-format=-2.4]
}
\toprule
\textbf{Asset} &
\textbf{Strategy} &
\textbf{Sharpe} &
\textbf{Norm. DD\,(\%)} &
\textbf{Accuracy\,(\%)} &
\textbf{Norm. P\&L\,(\%)} \\
\midrule
PG & SMA       & 0.3366 & -137.3008 & 38.4615 & -0.0289 \\
   & Momentum  & 0.5655 & -88.9764 & 51.8987 & \textbf{0.1982} \\
   & PG-K1     & 0.4052 & -95.5979 & 52.2705 & 0.0002 \\
   & PG-K4     & \textbf{1.9297} & \textbf{-21.1768} & \textbf{53.5714} & 0.1259 \\
   & PG-K5     & -0.2370 & -217.9815 & 28.4900 & 0.0212 \\
\midrule
KO & SMA       & -1.0707 & -744.8740 & 37.5000 & -2.3589 \\
   & Momentum  & -0.5947 & -830.6733 & \textbf{51.8987} & -0.3386 \\
   & KO-K2     & 0.2541 & -95.9880 & 27.5720 & 0.0021 \\
   & KO-K3     & \textbf{0.4460} & \textbf{-48.5667} & 33.3333 & \textbf{0.1635} \\
\midrule
WMT & SMA       & 0.4044 & -222.4229 & 40.0000 & \textbf{3.0603} \\
    & Momentum  & \textbf{1.0375} & -86.2494 & \textbf{55.6962} & 1.0256 \\
    & WMT-K1    & 0.8867 & \textbf{-47.0113} & 52.3810 & 0.5274 \\
    & WMT-K2    & -0.0587 & -283.6463 & 44.4444 & 0.0358 \\
    & WMT-K3    & 0.7658 & -122.7574 & 40.8163 & 0.1552 \\
\bottomrule
\end{tabular}
\end{table*}

\begin{table*}[t]
\caption{Full-window results for the cryptocurrency asset.}
\label{tab:full-window-cryptocurrency}
\centering
\small
\begin{tabular}{
    l
    l
    S[table-format=-2.4]
    S[table-format=-5.4]
    S[table-format=3.4]
    S[table-format=-2.4]
}
\toprule
\textbf{Asset} &
\textbf{Strategy} &
\textbf{Sharpe} &
\textbf{Norm. DD\,(\%)} &
\textbf{Accuracy\,(\%)} &
\textbf{Norm. P\&L\,(\%)} \\
\midrule
BTC-USD & SMA          & 1.2008 & \textbf{-25.3361} & 50.0000 & \textbf{17.9007} \\
        & Momentum     & 2.3503 & -37.1121 & \textbf{53.9130} & 3.9322 \\
        & BTC-USD-K1   & 2.0912 & -62.6146 & 46.8354 & 1.7228 \\
        & BTC-USD-K2   & \textbf{2.7193} & -42.5705 & 46.4000 & 1.9139 \\
        & BTC-USD-K3   & 1.6560 & -77.5904 & 49.4759 & 0.3704 \\
        & BTC-USD-K4   & 2.4010 & -60.3815 & 37.7850 & 0.3997 \\
        & BTC-USD-K5   & 1.3351 & -54.5646 & 32.6733 & 0.4746 \\
\bottomrule
\end{tabular}
\end{table*}

\begin{table*}[t]
\caption{Full-window results for commodity assets.}
\label{tab:full-window-commodities}
\centering
\small
\begin{tabular}{
    l
    l
    S[table-format=-2.4]
    S[table-format=-5.4]
    S[table-format=3.4]
    S[table-format=-2.4]
}
\toprule
\textbf{Asset} &
\textbf{Strategy} &
\textbf{Sharpe} &
\textbf{Norm. DD\,(\%)} &
\textbf{Accuracy\,(\%)} &
\textbf{Norm. P\&L\,(\%)} \\
\midrule
GC=F & SMA       & 0.3953 & -177.3288 & 23.5294 & \textbf{0.9653} \\
     & Momentum  & \textbf{0.9763} & \textbf{-102.4973} & \textbf{45.5696} & 0.5012 \\
     & GC=F-K3   & -0.0911 & -929.7275 & 26.1628 & 0.0317 \\
     & GC=F-K4   & -0.0537 & -110.0603 & 32.2581 & 0.0006 \\
\midrule
CL=F & SMA       & 0.1126 & -190.3761 & 33.3333 & -1.7237 \\
     & Momentum  & 0.5768 & -66124.7544 & 44.3038 & -2.5449 \\
     & CL=F-K1   & 1.3193 & -62.5643 & 39.4469 & 0.0837 \\
     & CL=F-K2   & \textbf{1.3727} & -78.6009 & \textbf{50.0000} & 0.1011 \\
     & CL=F-K3   & 0.8215 & -78.6635 & 32.8947 & 0.3645 \\
     & CL=F-K4   & 0.9959 & \textbf{-30.5833} & 29.3286 & \textbf{0.4297} \\
\midrule
LITM.AS & SMA          & 0.7887 & \textbf{-15.6251} & 50.0000 & \textbf{16.6307} \\
        & Momentum     & -0.8292 & -63.8416 & 47.8261 & 7.0888 \\
        & LITM.AS-K1   & 0.4168 & -266.7627 & 42.9787 & 0.1531 \\
        & LITM.AS-K2   & -0.1518 & -79.3353 & 33.3333 & 2.2655 \\
        & LITM.AS-K4   & \textbf{2.2161} & -28.3303 & \textbf{58.1395} & 9.8508 \\
\bottomrule
\end{tabular}
\end{table*}

\clearpage

\section{Out-of-Sample Per-Asset Results}
\label{app:oos-results}

The following tables report held-out performance for the Momentum and SMA
baselines together with the ATSG candidates that passed the final evaluation
on the training period. The candidate rule specifications and
executable implementations were frozen before evaluation on the 2024-01-01 to
2025-06-01 test period.

A dagger (\(\dagger\)) marks an asset for which none of the eligible frozen
ATSG candidates produced positive simulated gross P\&L during the held-out
period. The marked assets are MSFT, PFE, MRK, WFC, PG, and WMT.

``Sharpe'' denotes the trade-level Sharpe statistic defined in
Section~\ref{sec:exp:baselines}. ``Norm.\ DD'' and ``Norm.\ P\&L'' denote
normalized drawdown and normalized P\&L, respectively. Higher values are
better for Sharpe, accuracy, and normalized P\&L, whereas values closer to
zero are better for normalized drawdown.

For each asset and metric, boldface identifies the strongest eligible
held-out value across the reported frozen ATSG candidates and both
baselines. Different ATSG candidates may therefore provide the strongest
result for different metrics. Strategies that produced no trades are
retained in the tables as zero-valued rows for transparency but are excluded
from metric-specific comparisons. The results measure coverage within the
frozen candidate set rather than the performance of one candidate selected
using training information alone.

\begin{table*}[t]
\caption{Out-of-sample results for technology assets.}
\label{tab:oos-technology}
\centering
\small
\sisetup{detect-weight=true, detect-family=true}
\begin{tabular}{
    l
    l
    S[table-format=-1.4]
    S[table-format=-5.4]
    S[table-format=2.4]
    S[table-format=-2.4]
}
\toprule
\textbf{Asset} &
\textbf{Strategy} &
\textbf{Sharpe} &
\textbf{Norm. DD\,(\%)} &
\textbf{Accuracy\,(\%)} &
\textbf{Norm. P\&L\,(\%)} \\
\midrule
AAPL & SMA       & 0.0000 & 0.0000 & 0.0000 & 0.0000 \\
     & Momentum  & 0.0159 & -311.3926 & \textbf{44.4444} & 0.2006 \\
     & AAPL-K1   & \textbf{0.1969} & \textbf{-75.5250} & 36.8421 & \textbf{0.2034} \\
     & AAPL-K2   & -1.0333 & -492.6277 & 32.5581 & -0.6756 \\
     & AAPL-K3   & -1.2910 & -381.9868 & 30.0000 & -1.9457 \\
     & AAPL-K4   & -0.5269 & -207.9999 & 37.7778 & -0.3345 \\
     & AAPL-K5   & -0.7142 & -274.7165 & 25.0000 & -1.2724 \\
\midrule
MSFT\textsuperscript{\(\dagger\)} & SMA      & -4.8700 & -448.7323 & 0.0000 & -10.6511 \\
     & Momentum  & -1.1531 & \textbf{-412.4105} & \textbf{33.3333} & -2.5308 \\
     & MSFT-K3   & \textbf{-0.7213} & -12148.3531 & \textbf{33.3333} & \textbf{-0.5231} \\
     & MSFT-K4   & -1.2829 & -1186.5809 & 31.7073 & -0.7610 \\
\midrule
TSLA & SMA       & 0.0000 & 0.0000 & 0.0000 & 0.0000 \\
     & Momentum  & 0.1636 & -102.9978 & 33.3333 & -0.2529 \\
     & TSLA-K1   & -0.0638 & -180.9325 & 25.6410 & -0.1784 \\
     & TSLA-K2   & \textbf{0.3083} & \textbf{-78.5978} & \textbf{40.0000} & \textbf{0.8459} \\
     & TSLA-K3   & -0.2285 & -219.4225 & 38.6364 & 0.4450 \\
     & TSLA-K4   & -0.4060 & -291.2597 & 30.0000 & -0.3142 \\
     & TSLA-K5   & -0.1508 & -177.4862 & 37.7358 & -0.2664 \\
\bottomrule
\end{tabular}
\end{table*}

\begin{table*}[t]
\caption{Out-of-sample results for healthcare assets.}
\label{tab:oos-healthcare}
\centering
\small
\sisetup{detect-weight=true, detect-family=true}
\begin{tabular}{
    l
    l
    S[table-format=-1.4]
    S[table-format=-5.4]
    S[table-format=2.4]
    S[table-format=-2.4]
}
\toprule
\textbf{Asset} &
\textbf{Strategy} &
\textbf{Sharpe} &
\textbf{Norm. DD\,(\%)} &
\textbf{Accuracy\,(\%)} &
\textbf{Norm. P\&L\,(\%)} \\
\midrule
JNJ & SMA       & -2.5519 & \textbf{-34.3464} & 0.0000 & -8.3859 \\
    & Momentum  & -2.6155 & -2035.6582 & 33.3333 & -3.5214 \\
    & JNJ-K1    & -0.1405 & -116.7999 & 33.3333 & -0.1504 \\
    & JNJ-K2    & \textbf{0.6249} & -189.5581 & \textbf{52.0833} & \textbf{0.2681} \\
    & JNJ-K3    & -0.7412 & -233.4683 & 32.5000 & -0.3772 \\
    & JNJ-K4    & 0.0000 & 0.0000 & 0.0000 & 0.0000 \\
\midrule
PFE\textsuperscript{\(\dagger\)} & SMA      & 0.0000 & 0.0000 & 0.0000 & 0.0000 \\
    & Momentum  & \textbf{0.9520} & \textbf{-26.1522} & \textbf{66.6667} & \textbf{1.5287} \\
    & PFE-K3    & -2.0444 & -311.5804 & 20.0000 & -0.6107 \\
    & PFE-K4    & -0.8915 & -1838.2308 & 25.0000 & -1.2540 \\
    & PFE-K5    & -1.8562 & -811.4710 & 20.0000 & -0.8180 \\
\midrule
MRK\textsuperscript{\(\dagger\)} & SMA      & 0.0000 & 0.0000 & 0.0000 & 0.0000 \\
    & Momentum  & \textbf{0.6115} & \textbf{-148.7147} & \textbf{66.6667} & \textbf{1.2668} \\
    & MRK-K4    & -0.6511 & -1378.6177 & 25.8065 & -0.4808 \\
\bottomrule
\end{tabular}
\end{table*}

\begin{table*}[t]
\caption{Out-of-sample results for financial assets.}
\label{tab:oos-financials}
\centering
\small
\sisetup{detect-weight=true, detect-family=true}
\begin{tabular}{
    l
    l
    S[table-format=-1.4]
    S[table-format=-5.4]
    S[table-format=2.4]
    S[table-format=-2.4]
}
\toprule
\textbf{Asset} &
\textbf{Strategy} &
\textbf{Sharpe} &
\textbf{Norm. DD\,(\%)} &
\textbf{Accuracy\,(\%)} &
\textbf{Norm. P\&L\,(\%)} \\
\midrule
JPM & SMA       & 0.0000 & 0.0000 & 0.0000 & 0.0000 \\
    & Momentum  & 0.7935 & -54.6305 & 55.5556 & 1.5870 \\
    & JPM-K1    & 0.7930 & -55.4456 & 40.0000 & 1.0378 \\
    & JPM-K2    & -0.7862 & -629.9973 & 31.9149 & -0.4346 \\
    & JPM-K3    & -0.3365 & -350.6212 & 47.7876 & -0.0462 \\
    & JPM-K4    & 0.2656 & -162.4975 & 50.0000 & 0.2644 \\
    & JPM-K5    & \textbf{1.3828} & \textbf{-39.1074} & \textbf{63.6364} & \textbf{1.8297} \\
\midrule
BAC & SMA       & 0.0000 & 0.0000 & 0.0000 & 0.0000 \\
    & Momentum  & 0.4075 & -57.1666 & 55.5556 & 0.5764 \\
    & BAC-K1    & 0.3244 & -77.5720 & 41.1765 & 0.4344 \\
    & BAC-K2    & \textbf{0.8307} & -59.6321 & \textbf{64.0000} & 0.8637 \\
    & BAC-K3    & 0.0058 & -85.7583 & 33.3333 & -0.2034 \\
    & BAC-K4    & 0.6529 & \textbf{-45.2827} & 46.6667 & \textbf{1.0641} \\
    & BAC-K5    & 0.1009 & -98.6380 & 29.5455 & 0.0815 \\
\midrule
WFC\textsuperscript{\(\dagger\)} & SMA       & 0.0000 & 0.0000 & 0.0000 & 0.0000 \\
    & Momentum  & -1.2719 & -541.5112 & 22.2222 & -3.1465 \\
    & WFC-K1    & -0.5329 & -247.3795 & 25.0000 & -2.2703 \\
    & WFC-K2    & -1.1702 & -1052.8104 & 19.5652 & -0.5804 \\
    & WFC-K3    & \textbf{-0.2234} & \textbf{-125.7033} & \textbf{30.0000} & \textbf{-0.0505} \\
\bottomrule
\end{tabular}
\end{table*}

\begin{table*}[t]
\caption{Out-of-sample results for energy assets.}
\label{tab:oos-energy}
\centering
\small
\sisetup{detect-weight=true, detect-family=true}
\begin{tabular}{
    l
    l
    S[table-format=-1.4]
    S[table-format=-5.4]
    S[table-format=2.4]
    S[table-format=-2.4]
}
\toprule
\textbf{Asset} &
\textbf{Strategy} &
\textbf{Sharpe} &
\textbf{Norm. DD\,(\%)} &
\textbf{Accuracy\,(\%)} &
\textbf{Norm. P\&L\,(\%)} \\
\midrule
XOM & SMA       & 0.0000 & 0.0000 & 0.0000 & 0.0000 \\
    & Momentum  & -0.8824 & -1487.1713 & 22.2222 & -1.7036 \\
    & XOM-K1    & -1.3953 & -313.0755 & 22.5806 & -0.5580 \\
    & XOM-K2    & \textbf{0.3513} & \textbf{-91.0439} & \textbf{50.0000} & \textbf{0.6123} \\
    & XOM-K3    & -1.1382 & -262.3841 & 30.6122 & -0.5776 \\
    & XOM-K4    & -1.7102 & -436.6392 & 28.5714 & -0.8713 \\
\midrule
CVX & SMA       & -0.9563 & \textbf{-11.8989} & \textbf{50.0000} & -5.2493 \\
    & Momentum  & -1.3325 & -981.6637 & 22.2222 & -3.7032 \\
    & CVX-K1    & -0.2698 & -709.9645 & 25.4902 & -0.0899 \\
    & CVX-K2    & -2.1311 & -741.0774 & 25.0000 & -1.2480 \\
    & CVX-K4    & \textbf{1.1577} & -33.3692 & \textbf{50.0000} & \textbf{1.4973} \\
    & CVX-K5    & 0.3890 & -97.9297 & 40.0000 & 0.7579 \\
\midrule
SLB & SMA       & 0.0000 & 0.0000 & 0.0000 & 0.0000 \\
    & Momentum  & \textbf{1.5333} & \textbf{-27.1175} & \textbf{77.7778} & \textbf{4.6722} \\
    & SLB-K1    & 1.0015 & -42.6025 & 45.4545 & 0.8827 \\
    & SLB-K2    & -1.5921 & -565.7461 & 29.0323 & -1.1369 \\
    & SLB-K3    & -1.4513 & -253.0833 & 39.6552 & -0.6963 \\
    & SLB-K4    & 0.1039 & -99.0555 & 33.3333 & 0.1781 \\
    & SLB-K5    & -2.1537 & -630.6336 & 36.6667 & -1.6710 \\
\bottomrule
\end{tabular}
\end{table*}

\begin{table*}[t]
\caption{Out-of-sample results for consumer-staples assets.}
\label{tab:oos-consumer-staples}
\centering
\small
\sisetup{detect-weight=true, detect-family=true}
\begin{tabular}{
    l
    l
    S[table-format=-1.4]
    S[table-format=-5.4]
    S[table-format=2.4]
    S[table-format=-2.4]
}
\toprule
\textbf{Asset} &
\textbf{Strategy} &
\textbf{Sharpe} &
\textbf{Norm. DD\,(\%)} &
\textbf{Accuracy\,(\%)} &
\textbf{Norm. P\&L\,(\%)} \\
\midrule
PG\textsuperscript{\(\dagger\)} & SMA       & -4.0630 & -644.2490 & 0.0000 & -4.4542 \\
   & Momentum  & \textbf{0.2752} & \textbf{-66.7077} & \textbf{66.6667} & \textbf{0.3122} \\
   & PG-K2     & -2.2664 & -810.5072 & 22.5000 & -0.7874 \\
\midrule
KO & SMA       & -0.7176 & \textbf{-11.7777} & 50.0000 & -3.5302 \\
   & Momentum  & 0.0628 & -128.9437 & \textbf{55.5556} & 0.1002 \\
   & KO-K2     & 0.3272 & -99.2952 & 37.5000 & 0.1666 \\
   & KO-K5     & \textbf{0.6814} & -35.3261 & 33.3333 & \textbf{1.0799} \\
\midrule
WMT\textsuperscript{\(\dagger\)} & SMA      & 0.0000 & 0.0000 & 0.0000 & 0.0000 \\
    & Momentum  & \textbf{2.1633} & \textbf{-29.2955} & \textbf{77.7778} & \textbf{6.0911} \\
    & WMT-K3    & -0.8680 & -946.7534 & 22.2222 & -1.0146 \\
\bottomrule
\end{tabular}
\end{table*}

\begin{table*}[t]
\caption{Out-of-sample results for the cryptocurrency asset.}
\label{tab:oos-cryptocurrency}
\centering
\small
\sisetup{detect-weight=true, detect-family=true}
\begin{tabular}{
    l
    l
    S[table-format=-1.4]
    S[table-format=-5.4]
    S[table-format=2.4]
    S[table-format=-2.4]
}
\toprule
\textbf{Asset} &
\textbf{Strategy} &
\textbf{Sharpe} &
\textbf{Norm. DD\,(\%)} &
\textbf{Accuracy\,(\%)} &
\textbf{Norm. P\&L\,(\%)} \\
\midrule
BTC-USD & SMA          & -1.2468 & -10766.3939 & 25.0000 & -12.1542 \\
        & Momentum     & \textbf{0.5355} & \textbf{-55.8871} & \textbf{50.0000} & \textbf{1.4387} \\
        & BTC-USD-K2   & -0.4023 & -265.4556 & 38.0952 & -1.2139 \\
        & BTC-USD-K3   & 0.5298 & -135.3868 & 34.7826 & 0.2871 \\
        & BTC-USD-K5   & -0.1494 & -153.1458 & 41.9355 & -0.7171 \\
\bottomrule
\end{tabular}
\end{table*}

\begin{table*}[t]
\caption{Out-of-sample results for commodity assets.}
\label{tab:oos-commodities}
\centering
\small
\sisetup{detect-weight=true, detect-family=true}
\begin{tabular}{
    l
    l
    S[table-format=-1.4]
    S[table-format=-5.4]
    S[table-format=2.4]
    S[table-format=-2.4]
}
\toprule
\textbf{Asset} &
\textbf{Strategy} &
\textbf{Sharpe} &
\textbf{Norm. DD\,(\%)} &
\textbf{Accuracy\,(\%)} &
\textbf{Norm. P\&L\,(\%)} \\
\midrule
GC=F & SMA       & 0.0000 & 0.0000 & 0.0000 & 0.0000 \\
     & Momentum  & \textbf{2.2901} & -8.5269 & \textbf{66.6667} & \textbf{4.0800} \\
     & GC=F-K1   & 0.5896 & \textbf{-3.5523} & \textbf{66.6667} & 1.2362 \\
     & GC=F-K2   & 0.0000 & 0.0000 & 0.0000 & 0.0000 \\
     & GC=F-K4   & -0.9570 & -922.9370 & 23.2558 & -0.2457 \\
\midrule
CL=F & SMA       & 0.0000 & 0.0000 & 0.0000 & 0.0000 \\
     & Momentum  & -0.9232 & -249.1021 & 33.3333 & -1.6953 \\
     & CL=F-K1   & \textbf{0.4723} & -143.2378 & 34.8837 & \textbf{0.2708} \\
     & CL=F-K2   & -1.1516 & -1346.6311 & \textbf{40.8451} & -0.4843 \\
     & CL=F-K3   & 0.0333 & -237.5029 & 30.0000 & -0.0133 \\
     & CL=F-K4   & -1.8921 & -407.2247 & 16.6667 & -2.6144 \\
     & CL=F-K5   & 0.2183 & \textbf{-125.5115} & 29.2683 & 0.1476 \\
\midrule
LITM.AS & SMA          & -0.4346 & -47.5946 & 50.0000 & -22.5668 \\
        & Momentum     & -0.7835 & -146.4201 & 44.4444 & -7.8922 \\
        & LITM.AS-K1   & -1.5129 & -37.9748 & 0.0000 & -12.9859 \\
        & LITM.AS-K2   & \textbf{2.8927} & \textbf{-30.1823} & \textbf{75.0000} & \textbf{26.6015} \\
        & LITM.AS-K3   & 0.7787 & -182.6569 & 42.8571 & 2.2242 \\
        & LITM.AS-K5   & -0.2030 & -3282.6405 & 31.0345 & -1.4814 \\
\bottomrule
\end{tabular}
\end{table*}

\clearpage

\section{LLM as a Judge Prompt}
\label{app:llm-judge-prompt}
The following prompt was used to have external LLMs (Gemini 2.5 Pro and Claude 4) evaluate and score the clarity and logical consistency of the generated trading strategies.

{\small
\begin{Verbatim}[breaklines=true,breakanywhere=true,breaksymbolleft={},fontsize=\small]
You are tasked with evaluating a trading strategy for its clarity, ease of understanding, and consistency of logic. Your goal is to provide a thorough analysis and assign a score based on these criteria.

Here is the trading strategy to be evaluated:

<trading_strategy>
{{TRADING_STRATEGY}}
</trading_strategy>

Please analyze the provided trading strategy, focusing on the following aspects:
1. Clarity: How well-explained and unambiguous are the strategy's components and steps?
2. Ease of understanding: How accessible is the strategy to traders of various experience levels?
3. Consistency of logic: Does the strategy maintain a coherent approach throughout, without contradictions or logical gaps?

Provide a detailed justification for your evaluation, addressing each of the above aspects. Consider the following questions in your analysis:
- Are all terms and concepts clearly defined?
- Is the strategy's workflow or decision-making process easy to follow?
- Are there any parts of the strategy that might be confusing or open to misinterpretation?
- Does the strategy maintain internal consistency in its approach and reasoning?
- Are there any logical flaws or contradictions in the strategy?

After your analysis, assign a score between 1 and 5, where:
1 = Poor (unclear, difficult to understand, inconsistent)
2 = Below Average
3 = Average
4 = Above Average
5 = Excellent (very clear, easy to understand, highly consistent)

Present your evaluation in the following format:
<evaluation>
<justification>
[Provide your detailed justification here, addressing clarity, ease of understanding, and consistency of logic]
</justification>
<score>
[Assign a score between 1 and 5]
</score>
</evaluation>

Ensure that your justification is thorough and supports the score you assign. Your evaluation should provide valuable feedback for improving the trading strategy if necessary.
\end{Verbatim}
}

\end{document}